\documentclass[10pt,twocolumn,letterpaper]{article}

\usepackage[pagenumbers]{cvpr}

\usepackage{cuted} 

\usepackage{graphicx}

\usepackage{caption} 
\usepackage{subcaption}
\usepackage{booktabs}
\usepackage{algorithm}
\usepackage[noend]{algpseudocode}
\algrenewcommand\algorithmicrequire{\textbf{Input:}}
\algrenewcommand\algorithmicensure{\textbf{Output:}}
\algrenewcommand\algorithmiccomment[1]{\hfill\textit{#1}}
\makeatletter
\AtBeginDocument{%
  \renewcommand{\theHALG@line}{\theHalgorithm.\arabic{ALG@line}}%
}
\makeatother
\definecolor{cvprblue}{rgb}{0.21,0.49,0.74}
\definecolor{tablegreen}{RGB}{0,115,62}
\definecolor{tablered}{RGB}{180,35,45}
\newcommand{\yesmark}{\textcolor{tablegreen}{\ensuremath{\checkmark}}}
\newcommand{\nomark}{\textcolor{tablered}{\ensuremath{\times}}}
\newcommand{\method}{\textsc{GTM}}

\usepackage[pagebackref,breaklinks,colorlinks,allcolors=cvprblue]{hyperref}

\def\confName{CVPR}
\def\confYear{2027}

\title{Generate, Track, Match (GTM):\\ Zero-Shot 3D Shape Correspondence via Video Generation}

\author{%
\begin{minipage}{\dimexpr\textwidth-2\tabcolsep\relax}
\centering\small
Roy Velich$^{1,\dagger,*}$ \enspace Gal Yona$^{1,\dagger,*}$ \enspace Noam Rotstein$^{1,6}$ \enspace Daniel Cremers$^{2,3}$ \enspace Thomas Dag\`es$^{2,3}$ \enspace Hila Chefer$^{4,\ddagger}$ \enspace Ron Kimmel$^{1,5,\ddagger}$\\
\fontsize{7.5}{9}\selectfont
$^{1}$Technion - Israel Institute of Technology \quad $^{2}$Technical University of Munich\\
$^{3}$Munich Center for Machine Learning \quad $^{4}$Black Forest Labs \quad $^{5}$Lumana \quad $^{6}$NVIDIA
\end{minipage}%
}

\makeatletter
\patchcmd{\@maketitle}{\vskip .375in}{\vskip 0pt}{}{\PackageError{GTM}{Title spacing patch failed}{}}
\patchcmd{\@maketitle}{\vspace*{24pt}}{\vspace*{0pt}}{}{\PackageError{GTM}{Author spacing patch failed}{}}
\patchcmd{\@maketitle}{\vspace*{12pt}}{\vspace*{0pt}}{}{\PackageError{GTM}{Title bottom spacing patch failed}{}}
\makeatother

\newlength{\gtmOriginalTextFloatSep}
\newlength{\gtmOriginalDblTextFloatSep}
\newlength{\gtmOriginalCaptionSkip}
\let\gtmOriginalSection\cvprsection
\let\gtmOriginalSubsection\cvprsubsection
\patchcmd{\cvprsection}{-10pt plus -2pt minus -2pt}{-8pt plus -2pt minus -2pt}{}{\PackageError{GTM}{Section spacing patch failed}{}}
\patchcmd{\cvprsection}{7pt}{6pt}{}{\PackageError{GTM}{Section bottom spacing patch failed}{}}
\patchcmd{\cvprsubsection}{-8pt plus -2pt minus -2pt}{-7pt plus -2pt minus -2pt}{}{\PackageError{GTM}{Subsection spacing patch failed}{}}
\patchcmd{\cvprsubsection}{5pt}{4pt}{}{\PackageError{GTM}{Subsection bottom spacing patch failed}{}}

\begin{document}
\raggedbottom
\maketitle
\begingroup
\renewcommand{\thefootnote}{\fnsymbol{footnote}}
\footnotetext[1]{\fontsize{7}{8}\selectfont Corresponding authors: \href{mailto:royve@campus.technion.ac.il}{royve@campus.technion.ac.il}, \href{mailto:gal.yona21@gmail.com}{gal.yona21@gmail.com}.}
\footnotetext[2]{Equal contribution. \quad\textsuperscript{\ensuremath{\ddagger}}Equal senior authorship.}
\endgroup

\begin{strip}
    \centering
    \vspace{-28pt}
    \makebox[\linewidth][c]{%
        \includegraphics[width=1.04\linewidth]{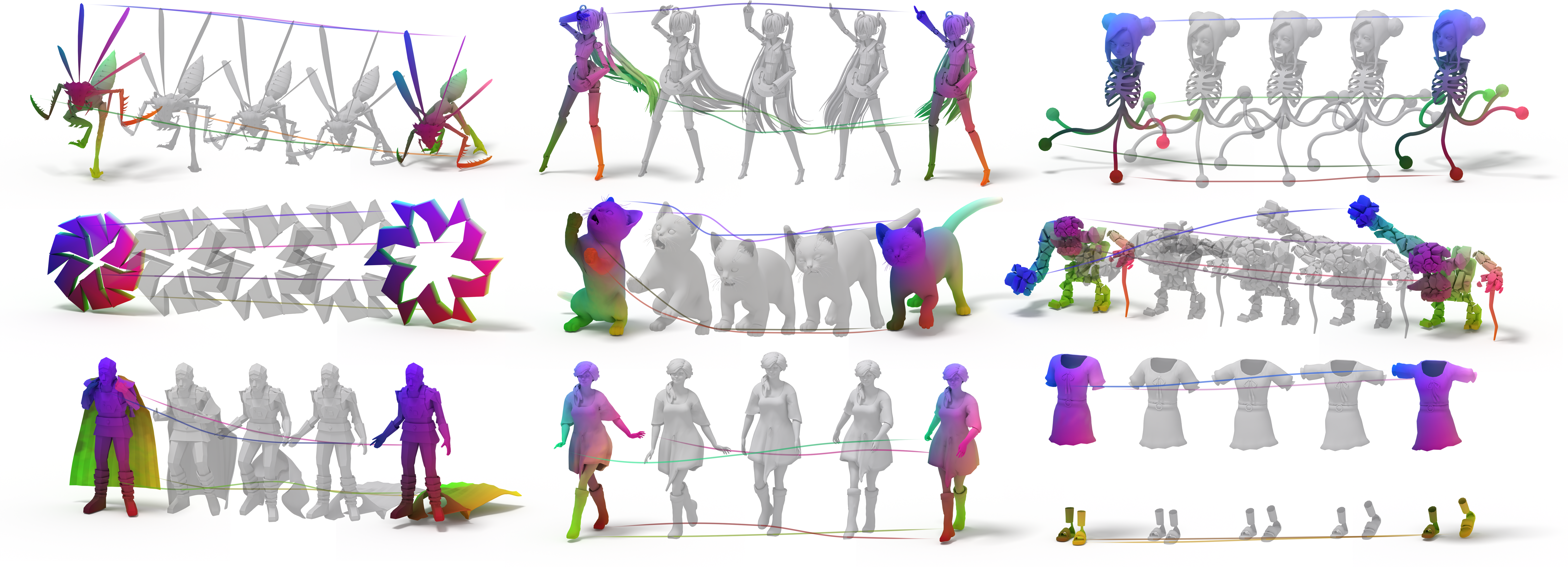}%
    }
    \captionsetup{hypcap=false}
    \vspace{-16pt}
    \captionof{figure}{Generate, Track, Match (GTM) harnesses the spatiotemporal prior of pretrained video models for computing zero-shot correspondences across diverse geometries and topologies. Source and target colors indicate correspondences. Translucent generated frames and curves through tracked points illustrate the transitions.}
    \captionsetup{hypcap=true}
    \label{fig:teaser}
\end{strip}

\begin{abstract}
\par\vspace{-12pt}\noindent
Dense correspondence between non-rigid 3D shapes remains challenging under large changes in pose and geometry, irregular sampling, and topological noise. We show that the spatiotemporal prior of a pretrained video model can be repurposed for this task. Our key insight is that a plausible visual transition must preserve the identity of parts as one shape morphs into the other, allowing correspondence to be treated as a by-product of temporal coherence. We introduce \emph{Generate, Track, Match} (\method{}), a zero-shot framework that generates transitions between multiview renderings of coarsely aligned shapes, tracks projected source points through the videos, and unprojects their final pixel locations onto the target geometry. Dense correspondence is then obtained by aggregating the results across views and generation seeds. \method{} requires no correspondence-specific training or category-specific template, supports meshes and point clouds, and avoids intermediate 3D reconstruction or deformation fitting. Across standard benchmarks, \method{} matches or surpasses the state of the art on TOPKIDS, DT4D$_r$ intra, and SMAL$_r$, and outperforms the comparable point-cloud baseline on FAUST$_r$ and SCAPE$_r$. We further introduce Objaverse-Animatch, a benchmark of complex animated assets, where \method{} substantially outperforms all evaluated baselines. Project page: \url{https://generate-track-match.github.io/}.
\end{abstract}

\vspace{-11pt}
\section{Introduction}
\label{sec:introduction}
\vspace{-5pt}

Non-rigid shape correspondence is a fundamental problem in 3D vision that seeks a dense point-to-point map from one shape to another. These maps allow registration and matching, in shape analysis and synthesis, and allow labels, textures, and deformations to be transferred between shapes~\cite{vankaick2011survey,zhuravlev2026nonrigid}. Reliable maps are hard to obtain when the shapes differ in pose, proportions, sampling, input representation, or topology.

Intrinsic and spectral methods handle many non-rigid pose changes well, but can be brittle to topological noise, where false connections alter geodesic distances and spectral operators~\cite{elad2003bending,ovsjanikov2012functional,cao2023robust}, which are also not natively defined on raw point clouds and require extra construction steps~\cite{sharp2020laplacian,cao2023multimodal}. Learned methods improve correspondence on familiar benchmarks, yet are often trained on synthetic collections dominated by isolated human and animal shapes with clean, noiseless sampling, which limits transfer to garments, accessories, interacting objects, and unfamiliar topology. Foundation models offer broader visual and semantic priors, but the methods built on them remain constrained. Matching lifted image features directly is far less accurate than trained methods~\cite{dutt2024diff3f}, while other approaches fall back on a spectral solve~\cite{abdelreheem2023zeroshot} or require per-pair optimization~\cite{sun2024srif}. Template-based methods~\cite{liu2026gamma} are limited to the categories their articulated templates cover.

Dynamic generative models offer a different prior: knowledge of both 3D structure and how shapes move~\cite{rotstein2026joints}. While 4D models would be a natural fit, video models are more mature, benefiting from far more abundant training data. Despite operating natively in 2D, they generate high-quality, temporally coherent motion that reflects implicit 3D understanding~\cite{yang2026geonext,rotstein2025pathways,wiedemer2025videoreasoners}. Conditioned on source and target frames, these models can synthesize the intervening motion, providing cues for dense correspondence.
To bring this mechanism to 3D, we first coarsely align the shapes to reduce orientation differences that can lead to implausible video transitions. We then render both shapes from shared viewpoints and tile each shape's views into a single frame. We \textbf{generate} videos interpolating between the source and target frames using a pretrained video model. The resulting multiview video lets us \textbf{track} visible source points in each view with a strong pretrained 2D tracker, then map valid endpoints back to the target using the known rendering geometry. To handle generation and tracking errors, we \textbf{match} the shapes by robustly fusing candidates across views using tracker visibility, viewpoint redundancy, and cross-view agreement, then fill missing assignments to obtain a dense map. These stages define Generate, Track, Match (\method{}), our zero-shot framework requiring no correspondence-specific training, shape template, or per-pair network fitting.

We evaluate \method{} on seven standard benchmark settings covering near-isometric, non-isometric, and topologically noisy shapes, as well as on point-cloud inputs, with and without optional spectral refinement. Without any correspondence training, \method{} reduces the error of the zero-shot Diff3F baseline by a factor of 6 to 15 and is competitive with correspondence-trained and pair-fitted methods. Its advantage is clearest where spectral pipelines struggle: it obtains the lowest error on the topologically noisy TOPKIDS, and its unrefined map matches the best reported result on the non-isometric SMAL$_r$. To test generalization beyond humans and animals, we introduce Objaverse-Animatch, a benchmark of 325 pairs of animated assets with multiple objects and disconnected components. There, \method{} substantially reduces the error of the strongest baseline and succeeds on every pair, while several popular baselines fail on up to half of them.

Our main contributions are:
\begin{itemize}
    \item A novel method for zero-shot 3D correspondence through generated video.
    \item A formulation combining multi-view observations and point-tracker predictions to refine correspondence.
    \item Objaverse-Animatch, a benchmark of in-the-wild shapes, and evidence of broad generalization.
\end{itemize}

\vspace{-2pt}
\section{Related Work}
\label{sec:related}

\vspace{-3pt}
\paragraph{Metric and spectral correspondence.}
Intrinsic metric methods form the foundation of non-rigid shape matching. MDS embeds geodesic distances into a bending-invariant canonical form~\cite{elad2003bending}, extendable to Riemannian and Finsler metrics~\cite{dages2025finsler,dages2026harnessing}, while GMDS matches surfaces by minimizing intrinsic distortion~\cite{bronstein2006gmds,aflalo2016spectral}, approximating the Gromov-Hausdorff and Gromov-Wasserstein distances between surfaces metric spaces~\cite{memoli2005isometry,memoli2011gromov}.
Functional maps represent correspondence as a compact operator between Laplace-Beltrami spectral function spaces~\cite{ovsjanikov2012functional,halimi2018self,sharp2020laplacian,velich2026learning}. Despite their limitations~\cite{bracha2024unsupervised,bracha2024wormhole}, they underpin many 3D shape-matching methods~\cite{andreux2014anisotropic,li2020shape,weber2024finsler}.
Classical pipelines use hand-crafted descriptors such as HKS and WKS, or align scale-invariant LBO eigenfunctions~\cite{sun2009hks,aubry2011wave,bracha2020aligning}.
Deep methods instead learn descriptors using supervised, unsupervised, or self-supervised objectives~\cite{litany2017deep,halimi2019unsupervised,roufosse2019surfnet,donati2020geomfmaps,sharp2022diffusionnet,yona2025neural, bensaid2023partial}. Recent approaches support meshes and point clouds~\cite{cao2023multimodal}, adapt features to individual shape pairs~\cite{cao2023robust}, or combine geometric descriptors with lifted DINO features~\cite{ye2026sgmatch}.
DiffuMatch estimates and FRIDU refines correspondence using functional-map diffusion priors~\cite{pierson2025diffumatch,rimon2025fridu}.
Unlike these methods, \method{} needs neither geodesic distances nor an LBO basis for its initial map.

\vspace{-8pt}
\paragraph{Visual foundation-model priors.}
Zero-Shot 3D Shape Correspondence~\cite{abdelreheem2023zeroshot} matches semantic regions across multiview renders using pretrained language and vision models, then lifts them to 3D to constrain functional maps. UniMatch~\cite{xiao2026unimatch} trains a matcher using language-guided part relations. Diff3F~\cite{dutt2024diff3f} lifts pretrained diffusion and self-supervised image features to surfaces for direct matching. Geometry-aware self-supervision adapts DINOv3 features to partial 3D observations~\cite{ehm2026geolora}.
NSR~\cite{du2025hnsr} extracts hierarchical features from pretrained 3D generative models and matches shapes from coarse semantics to fine geometry.
These methods match features or regions rather than track temporal trajectories~\cite{jung2026tapnextpp, singer2026relift}.

\vspace{-8pt}
\paragraph{Pair-specific deformation and category templates.}
SNK trains neural modules for each shape pair and derives correspondence from the fitted deformation~\cite{attaiki2023snk}. GAMMA instead fits a category-specific articulated template to each scan and transfers correspondence through the template~\cite{liu2026gamma}. \method{} requires neither pair-specific deformation fitting nor a category template.

\vspace{-8pt}
\paragraph{Generative models for geometric and temporal reasoning.}
Generative models have been repurposed for monocular depth~\cite{ke2024marigold}, joint depth and normal prediction with video models~\cite{yang2026geonext}, motion control~\cite{singer2025time}, image editing through generated transitions~\cite{rotstein2025pathways}, and zero-shot visual reasoning~\cite{wiedemer2025videoreasoners}.
SRIF uses diffusion-generated image morphs to reconstruct intermediate point clouds, then fits a continuous normalizing flow between the shapes~\cite{sun2024srif}.
\method{} generates video transitions between rendered shapes, then applies pretrained point trackers~\cite{jung2026tapnextpp} to obtain 2D trajectories and visibility predictions, from which it derives 3D correspondences.

\vspace{-8pt}
\paragraph{Method comparison.}
\Cref{tab:method-properties} compares properties relevant to generalization beyond curated benchmarks. Correspondence-specific training can restrict transfer to familiar shape distributions. Templates restrict it to compatible shapes. LBO dependence introduces sensitivity to topological noise, non-manifolds, disconnected components, and thin structures.
Point-cloud support broadens inputs but retains these limitations when reliable spectral decomposition is required.
Foundation-model priors may broaden transfer through diverse training data, but direct visual-feature matching can be ambiguous.
Motion priors add correspondence cues by capturing gradual motion and deformation.
The \emph{Generalization} column summarizes our qualitative assessment of each method's ability to match unfamiliar shapes with complex geometry and topology.
Only \method{} combines all listed properties.

\begin{table}[t]
    \centering
    \caption{Method properties: correspondence training (corr.\ train.), test-time optimization (test opt.), template-free operation (Temp free), Laplace-Beltrami operator (LBO), point clouds (PC), foundation models (Found.), motion and deformation priors, and generalization.
    }
    \vspace{-4pt}
    \label{tab:method-properties}
        \scriptsize
    \setlength{\tabcolsep}{2.5pt}
    \setlength{\aboverulesep}{0pt}
    \setlength{\belowrulesep}{0pt}
    \resizebox{\columnwidth}{!}{%
        \begin{tabular}{@{}lccccccc|c@{}}
            \toprule
            Method & \shortstack{No corr.\\train.} & \shortstack{No test\\opt.} & \shortstack{Temp.-\\free} & \shortstack{LBO-\\free} & PC & Found. & \shortstack{Motion\\prior} & \shortstack{General-\\ization} \\
            \midrule
            FM~\cite{ovsjanikov2012functional} & \yesmark & \nomark & \yesmark & \nomark & \nomark & \nomark & \nomark & \nomark \\
            SNK~\cite{attaiki2023snk} & \yesmark & \nomark & \yesmark & \nomark & \nomark & \nomark & \nomark & \nomark \\
            ULRSSM~\cite{cao2023robust} & \nomark & \nomark & \yesmark & \nomark & \nomark & \nomark & \nomark & \nomark \\
            DiffuMatch~\cite{pierson2025diffumatch} & \nomark & \nomark & \yesmark & \nomark & \nomark & \nomark & \nomark & \nomark \\
            SSLMSM~\cite{cao2023multimodal} & \nomark & \yesmark & \yesmark & \nomark & \yesmark & \nomark & \nomark & \nomark \\
            UniMatch~\cite{xiao2026unimatch} & \nomark & \yesmark & \yesmark & \nomark & \nomark & \yesmark & \nomark & \nomark \\
            SGMatch~\cite{ye2026sgmatch} & \nomark & \nomark & \yesmark & \nomark & \nomark & \yesmark & \nomark & \nomark \\
            GAMMA~\cite{liu2026gamma} & \yesmark & \nomark & \nomark & \yesmark & \yesmark & \nomark & \nomark & \nomark \\
            SRIF~\cite{sun2024srif} & \yesmark & \nomark & \yesmark & \yesmark & \yesmark & \yesmark & \nomark & \nomark \\
            Diff3F~\cite{dutt2024diff3f} & \yesmark & \yesmark & \yesmark & \yesmark & \yesmark & \yesmark & \nomark & \nomark \\
            NSR~\cite{du2025hnsr} & \yesmark & \yesmark & \yesmark & \yesmark & \nomark & \yesmark & \nomark & \nomark \\
            \midrule
            \textbf{\method{} (Ours)} & \yesmark & \yesmark & \yesmark & \yesmark & \yesmark & \yesmark & \yesmark & \yesmark \\
            \bottomrule
        \end{tabular}%
        \vspace{-4pt}    }
\end{table}

\begin{figure}[t]
    \centering
    \includegraphics[width=\columnwidth]{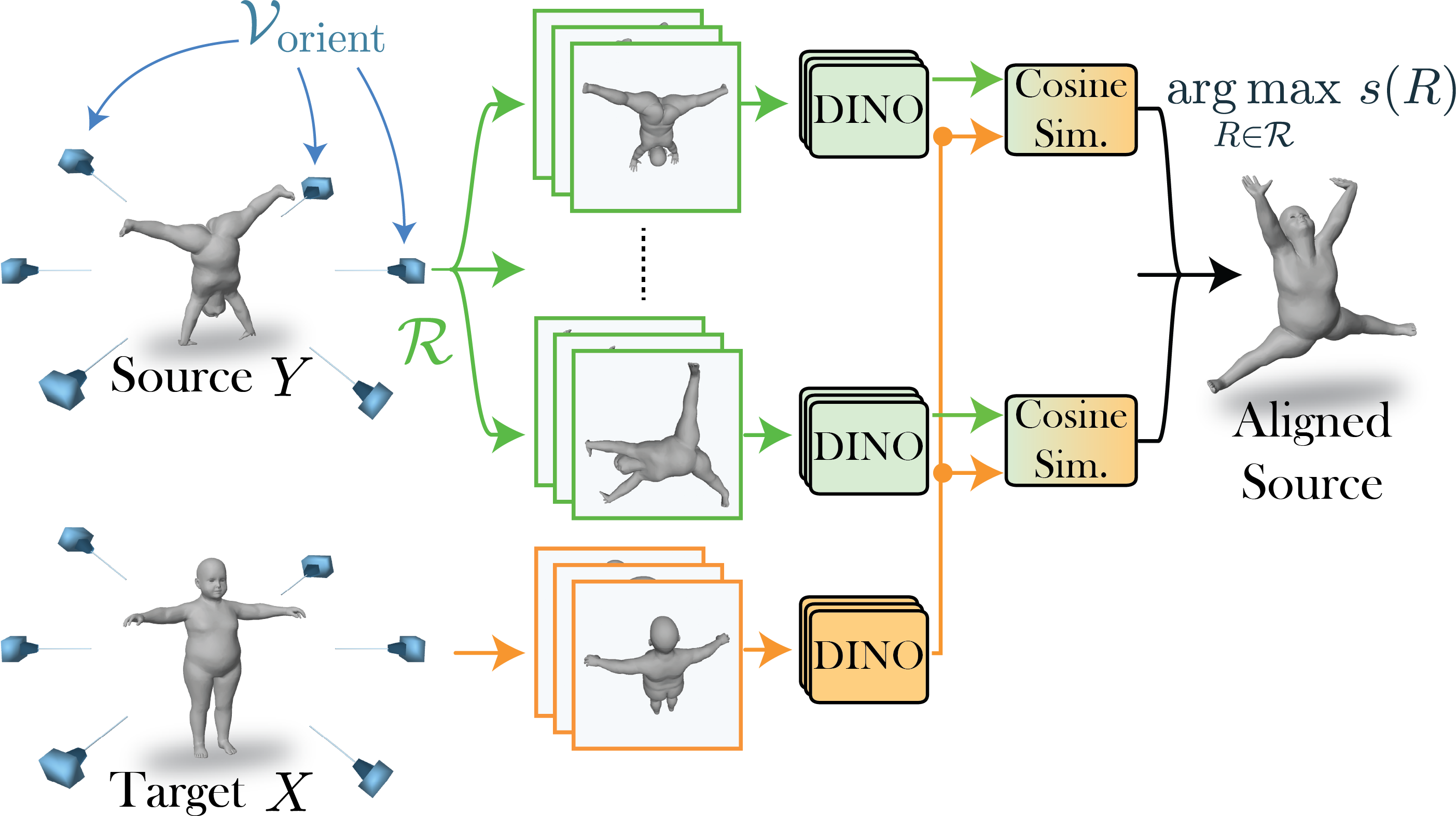}
    \caption{DINOv3-based pairwise orientation alignment.}
    \label{fig:orientation-alignment}
    \vspace{-5pt}
\end{figure}

\vspace{-4pt}
\section{Method}
\label{sec:method}

\begin{figure*}[t]
    \centering
    \vspace{-6pt}
    \includegraphics[width=\textwidth]{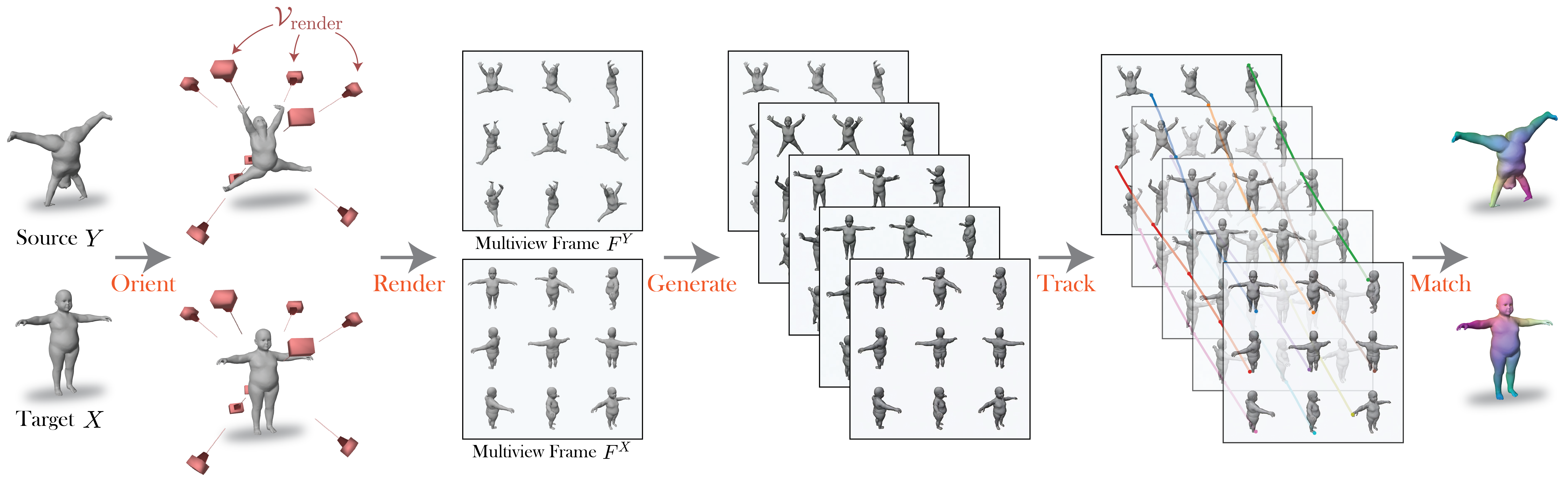}
    \vspace{-16pt}
    \caption{\textbf{GTM overview.} \textbf{Orient} the source toward the target and \textbf{render} shared views by projecting both shapes into images. \textbf{Generate} transitions with a pretrained video model, \textbf{track} projected source pixels with a point tracker, and \textbf{match} in 3D by unprojecting tracked pixels onto the target and fusing candidate target points across views and seeds into a dense correspondence map.
    }
    \vspace{-6pt}
    \label{fig:method-overview}
\end{figure*}

\vspace{-2pt}
\subsection{Problem and Overview}
Let $Y=(y_i)_{i=1}^{n}$ be the source shape and $X=(x_j)_{j=1}^{m}$ the target shape, with connectivity when available. Throughout this work, a \emph{point} denotes a 3D position on an input shape, either a mesh vertex or a point in a point cloud. We seek a dense directed map $p:\{1,\ldots,n\}\rightarrow\{1,\ldots,m\}$ that assigns each source point $y_i$ to one target point $x_{p(i)}$, although the map need not be bijective.

We render both shapes from a shared set of viewpoints and tile their renderings into source and target \emph{multiview frames} $F^Y$ and $F^X$, placing the same viewpoint in matching cells. A video model interpolates between these frames while preserving their layout, producing a \emph{multiview video}. We track pixels through the video and associate their initial and final locations with the rendered points to obtain candidate correspondences, which we combine into the final map. \Cref{fig:method-overview} summarizes \method{}. The following subsections describe each stage, with implementation settings provided in the supplementary material.

\subsection{Orient}
\label{sec:orientation}
This stage receives the source shape $Y$ and target shape $X$. After centering and scaling each shape to a unit sphere, we coarsely rotate the source toward the fixed target. This reduces large orientation differences that can lead to implausible video transitions. Exact rigid alignment is neither required nor generally possible between non-rigid shapes.

Let $\mathcal R$ be a finite set of candidate source rotations. We construct it by distributing directions nearly uniformly over the sphere with a Fibonacci lattice~\cite{gonzalez2010fibonacci}, combining each direction with several roll angles, and including the identity. For every $R\in\mathcal R$, we render $R(Y)$ and $X$ from the same comparison viewpoints $\mathcal V_{\mathrm{orient}}$ and extract L2-normalized DINOv3 CLS features~\cite{simeoni2025dinov3}. We compute
\begin{equation}
s(R) = \frac{1}{|\mathcal V_{\mathrm{orient}}|}
\sum_{v\in\mathcal V_{\mathrm{orient}}}
\left\langle f_v^{R(Y)},f_v^X\right\rangle.
\end{equation}
Here, $s(R)$ is the mean cosine similarity across corresponding views. We select $R^\star=\arg\max_{R\in\mathcal R}s(R)$. Averaging across viewpoints reduces ambiguity from any single image. The stage outputs the source rotated by $R^\star$ together with the unchanged target, as illustrated in \cref{fig:orientation-alignment}.


\subsection{Render}
\label{sec:multiview-rendering}
\vspace{-1pt}
This stage receives the source coarsely oriented toward the target and produces source and target multiview frames $F^Y$ and $F^X$ from a shared set of rendering viewpoints $\mathcal V_{\mathrm{render}}$. Unlike $\mathcal V_{\mathrm{orient}}$, these viewpoints are chosen to provide broad surface coverage of both shapes.

We form a candidate set $\mathcal V_{\mathrm{cand}}$ from approximately evenly spaced directions around the shapes, excluding extreme top and bottom views. Starting with $\mathcal V_{\mathrm{render}}=\emptyset$, we greedily add the candidate that reveals the largest fraction of source and target points not visible from previously selected viewpoints. Both shapes receive equal weight, and the process continues until the desired number of viewpoints is reached.
For each $v\in\mathcal V_{\mathrm{render}}$, we render both shapes with identical camera settings and neutral shading to obtain $I_v^Y$ and $I_v^X$. We tile corresponding views into matching cells of $F^Y$ and $F^X$. The paired multiview frames are passed to the video model in the next stage, allowing all selected view transitions to be generated in one inference call.

\subsection{Generate}
\label{sec:video-generation}
This stage receives the source and target multiview frames $F^Y$ and $F^X$ and outputs multiple multiview videos transitioning from source to target. For each video, we give $F^Y$ and $F^X$ to the frozen Wan2.2 video model~\cite{wan2025} as the start and end frames. A text prompt requests a gradual deformation without camera motion.
To reduce dependence on any single stochastic transition, we repeat generation with different video-generation seeds while keeping the frames, prompt, and inference settings fixed. The resulting videos are processed independently in the tracking stage.

\subsection{Track}
\label{sec:tracking}
This stage receives multiview videos generated with different seeds and outputs \emph{observations} associating source points with candidate target points. Since every video preserves the cell layout of $F^Y$ and $F^X$, we extract each cell over time to obtain a per-view video from $I_v^Y$ to $I_v^X$.
For each source point $y_i$ appearing in $I_v^Y$, we project it to a starting pixel $u_0$ and track it through the per-view video using frozen TAPNext++~\cite{jung2026tapnextpp}. The tracker returns a pixel trajectory $(u_t)_{t=0}^{T}$ and a visibility logit for each frame. A positive final-frame logit indicates that the tracker predicts the point to be visible. If $u_T$ lies on the target shape in $I_v^X$, we unproject it to a candidate target point. Tracks ending outside the image or on the background produce no candidate.
Each accepted candidate, together with its viewpoint, video-generation seed, final pixel, and final visibility logit, forms one observation. The logit describes predicted visibility at the tracked pixel, not correspondence correctness. Repeating the process across viewpoints and generated videos yields multiple observations for each source point.

\subsection{Match}
\label{sec:fusion}
This stage receives the observations for each source point across all viewpoints and generated videos and combines them into an initial correspondence map $\hat p$. For a source point $y_i$, let $\mathcal O_i$ denote its observations and $\ell_o$ the final visibility logit of observation $o$. We retain observations with $\ell_o>0$, or all observations if none satisfy this condition, and denote the resulting set by $\widetilde{\mathcal O}_i$.
Each retained observation $o$ proposes a target point $x_{j_o}$. We assign it the reliability weight $w_o=q_o c_o r_o$, where the three factors are defined below. Let $J_i=\{j_o:o\in\widetilde{\mathcal O}_i\}$ contain the proposed target indices. We select their weighted target-space medoid
\begin{equation}
    \label{eq:target-medoid}
    \vspace{-2pt}
    \hat p(i)=\arg\min_{j\in J_i}
    \sum_{o\in\widetilde{\mathcal O}_i}
    w_o\lVert x_j-x_{j_o}\rVert_2.
    \vspace{-2pt}
\end{equation}
This selects the proposed target point with the smallest weighted distance to all candidate points. The factors $q_o$, $c_o$, and $r_o$ account for tracker confidence, viewpoint redundancy, and cross-view agreement, respectively.

\vspace{-8pt}
\paragraph{Tracker confidence.}
We set $q_o=\operatorname{sigmoid}(\ell_o)$, giving more weight to observations whose final pixels are more confidently visible according to TAPNext++. This score measures tracking visibility rather than correspondence correctness (\cref{fig:tracker-confidence}).

\vspace{-8pt}
\paragraph{Camera-redundancy correction.}
For each generated video $s$, let $\widetilde{\mathcal O}_{i,s}\subseteq\widetilde{\mathcal O}_i$ contain the retained observations of source point $y_i$ from that video. Nearby viewpoints in this set may provide nearly duplicate observations. Let $k_{\mathrm{ang}}(\theta_{oo'})$ be a smooth similarity score that decreases with the angle between the viewing directions of $o$ and $o'$. We compute $c_o=\bigl[\sum_{o'\in\widetilde{\mathcal O}_{i,s}} k_{\mathrm{ang}}(\theta_{oo'})\bigr]^{-1}$. The sum includes $o$ itself. An isolated viewpoint receives $c_o$ close to one; nearby views share their total influence (\cref{fig:camera-redundancy}).

\vspace{-8pt}
\paragraph{Cross-view reprojection agreement.}
We next test whether the target point $x_{j_o}$ proposed by observation $o$ agrees with tracks from other viewpoints. Let $\mathcal C_o$ contain retained observations of $y_i$ across all generated videos whose viewpoints differ from that of $o$ and in which $x_{j_o}$ is visible. For each $o'\in\mathcal C_o$, let $v_{o'}$ be its viewpoint and $u_T^{o'}$ its final tracked pixel. We project $x_{j_o}$ into the rendered target image $I_{v_{o'}}^X$ from that viewpoint and let $d_{oo'}$ be the pixel distance between the projection and $u_T^{o'}$. We convert this error into an agreement score $k_{\mathrm{pix}}(d_{oo'})$, with smaller distances receiving higher scores. We compute $r_o=\sum_{o'\in\mathcal C_o}k_{\mathrm{pix}}(d_{oo'})$, so a candidate that agrees with tracks from other viewpoints retains a large $r_o$. We use $r_o=1$ when no valid comparison exists (\cref{fig:reprojection-agreement}).

\vspace{3pt}
We optionally address errors or missing assignments in the initial map with the following geometric steps:

\begin{figure}[t]
    \centering
    \begin{subfigure}{\columnwidth}
        \centering
        \includegraphics[width=0.97\columnwidth]{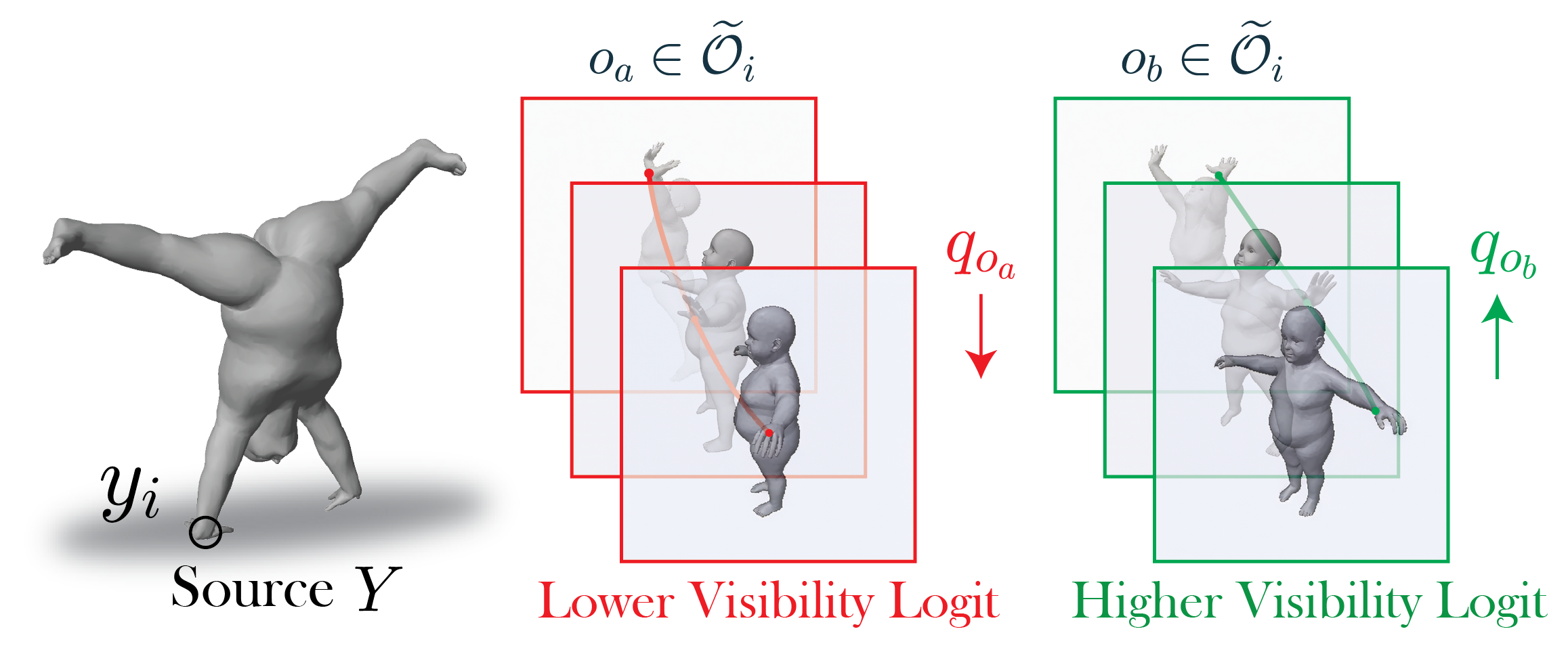}
        \caption{Higher visibility gives candidate target points more weight.}
        \label{fig:tracker-confidence}
    \end{subfigure}
    \vspace{-0.4em}
    \begin{subfigure}{\columnwidth}
        \centering
        \includegraphics[width=\columnwidth,trim={31.9bp 25.6bp 0bp 0bp},clip]{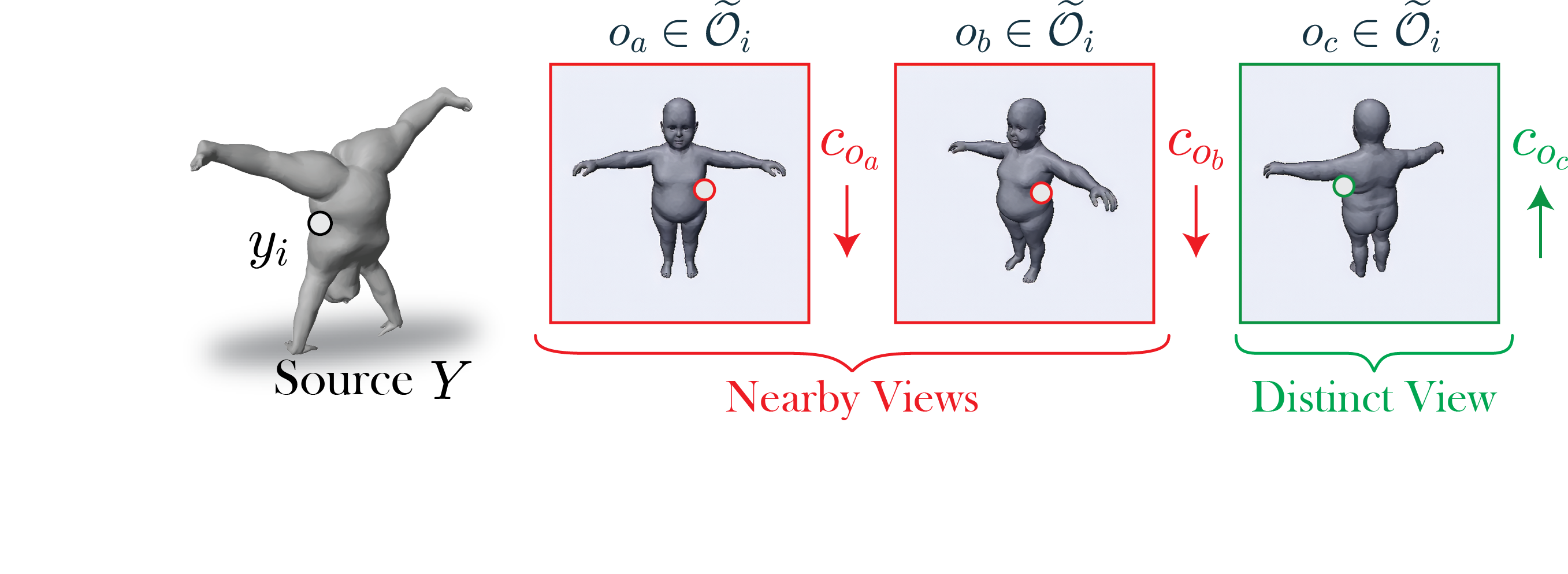}
        \caption{Candidate target points from nearby views receive less weight.}
        \label{fig:camera-redundancy}
    \end{subfigure}
    \vspace{-0.4em}
    \begin{subfigure}{\columnwidth}
        \centering
        \includegraphics[width=\columnwidth]{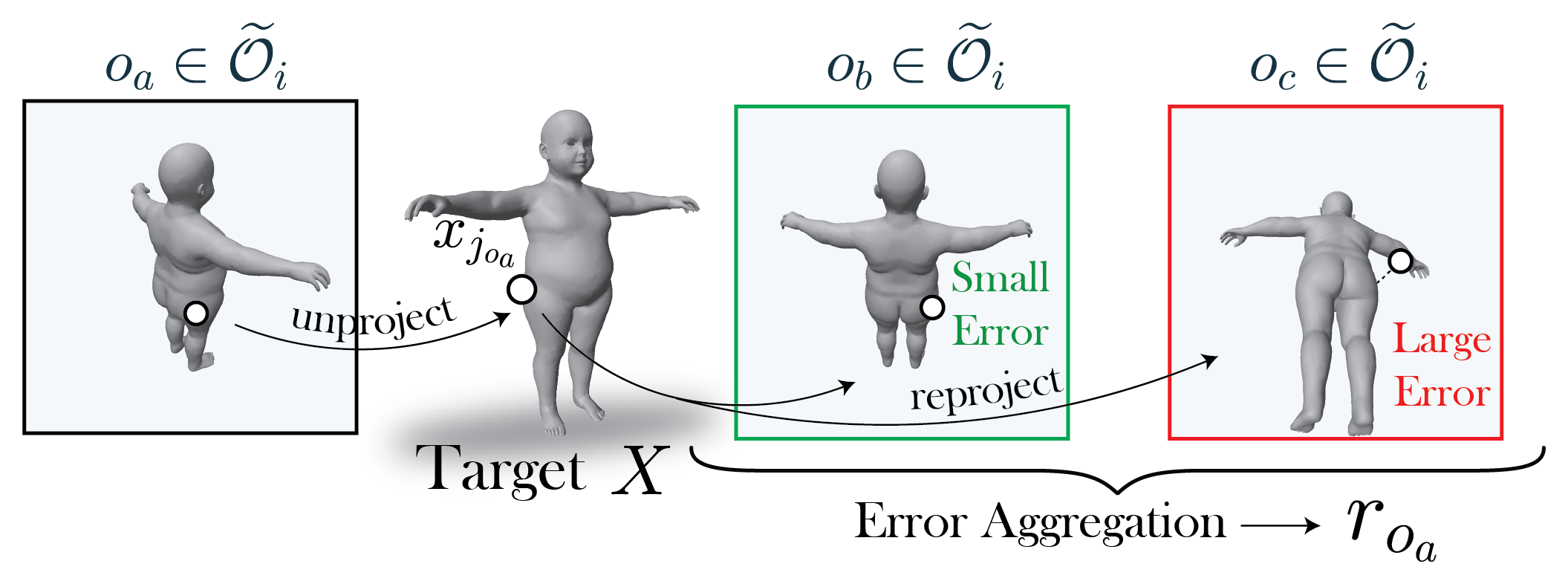}
        \caption{Reprojection agreement increases candidate target point weights.}
        \label{fig:reprojection-agreement}
    \end{subfigure}
    \caption{Reliability weighting during candidate fusion.}
    \label{fig:observation-weighting}
\end{figure}

\vspace{-10pt}
\paragraph{Local-consistency rejection.}
For each matched source point, we find its 64 nearest matched source neighbors and compute the coordinate-wise median of their assigned target positions. We reject its assignment if the Euclidean distance to this target median exceeds the mean source-space distance to those neighbors.

\begin{figure}[t]
    \centering
    \includegraphics[width=\columnwidth]{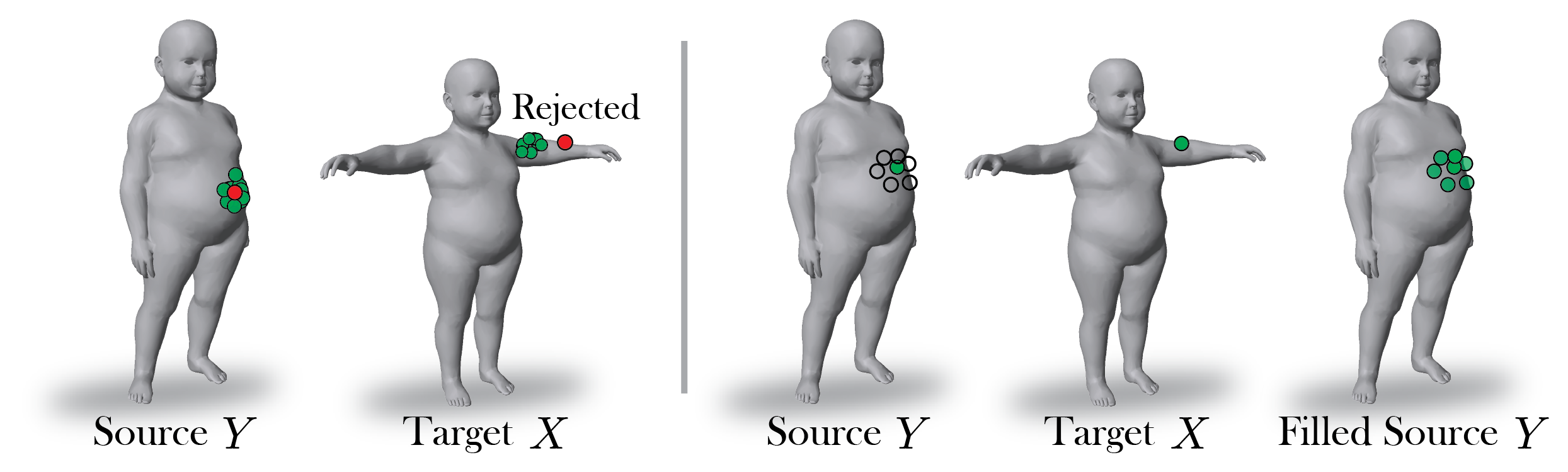}
    \vspace{-12pt}
    \caption{Local rejection and missing-assignment filling.}
    \label{fig:rejection-filling}
    \vspace{-3pt}
\end{figure}

\vspace{-8pt}
\paragraph{Missing-assignment filling.}
Each remaining unassigned source point copies the target match of its nearest assigned source point, producing a complete map $p$. Both steps are illustrated in \cref{fig:rejection-filling}.
Either the supported assignments in $\hat p$ or the completed map $p$ can initialize optional spectral refinement. We use Spec.-ICP~\cite{ovsjanikov2012functional} and ZoomOut~\cite{melzi2019zoomout}, and evaluate the initial and refined outputs separately.

\begin{table*}[t]
    \centering
    \caption{Mesh mean geodesic error $(\times100)$, lower is better. F/S/H/M/T denote FAUST$_r$, SCAPE$_r$, SHREC19$_r$, SMAL$_r$, TOPKIDS. Di/Dx denote DT4D$_r$ intra-/inter-class. Checks mark zero-shot methods, S/L spectral/learned refinement, and dashes unreported results. Test-time adaptation fits parameters per pair. For \method{}, 1 seed averages six single-seed evaluations and 6 seeds fuses predictions.}
    \vspace{-6pt}
    \label{tab:surface-results}
    \scriptsize
    \setlength{\tabcolsep}{2pt}
    \begin{tabular*}{\textwidth}{@{\extracolsep{\fill}}lclccccccc@{}}
        \toprule
        Method & Zero-shot & Refinement & F & S & H & M & T & Di & Dx \\
        \midrule
        \multicolumn{10}{@{}l}{\emph{Initial correspondence without functional maps}} \\
        Diff3F~\cite{dutt2024diff3f} & \yesmark & None & 20.70 & 22.10 & 26.30 & 28.40 & 31.00 & - & - \\
        GAMMA~\cite{liu2026gamma} & \nomark & None & 1.50 & 1.80 & \textbf{3.00} & \textbf{2.40} & 2.90 & - & - \\
        GAMMA & \nomark & Spec.-ICP (S) & \textbf{1.30} & \textbf{1.70} & 3.10 & 3.70 & 2.30 & - & - \\
        GAMMA & \nomark & ZoomOut (S) & 1.50 & 1.90 & 3.20 & 6.00 & 3.30 & - & - \\
        
        \method{} (ours, 1 seed) & \yesmark & None & 2.17 & 2.71 & 4.33 & 2.71 & 2.20 & 1.92 & 4.27 \\
        \method{} (ours, 6 seeds) & \yesmark & None & 2.05 & 2.52 & 4.17 & \textbf{2.40} & 2.05 & 1.80 & 4.00 \\
        \method{} (ours, 6 seeds) & \yesmark & Spec.-ICP (S) & 1.56 & 2.16 & 4.15 & 2.96 & \textbf{1.81} & 1.02 & 4.06 \\
        \method{} (ours, 6 seeds) & \yesmark & ZoomOut (S) & 1.60 & 2.29 & 4.03 & 5.69 & 2.73 & \textbf{0.90} & 4.89 \\
        \midrule
        \multicolumn{10}{@{}l}{\emph{Deep functional-map methods}} \\
        ULRSSM~\cite{cao2023robust} & \nomark & Test-time adaptation (L) & 1.60 & 1.90 & 4.60 & 3.90 & 9.20 & \textbf{0.90} & 4.10 \\
        Sync. Diffusion~\cite{cao2024synchronous} & \nomark & None & 1.50 & 1.80 & 3.40 & 3.60 & 5.40 & \textbf{0.90} & 3.90 \\
        SGMatch~\cite{ye2026sgmatch} & \nomark & Test-time adaptation (L) & 1.40 & 1.80 & 3.30 & 2.50 & 2.90 & 1.00 & \textbf{3.40} \\
        UniMatch~\cite{xiao2026unimatch} & \nomark & None & 1.60 & 1.90 & 3.20 & 4.80 & 5.90 & - & - \\
        DiffuMatch~\cite{pierson2025diffumatch} & \nomark & ZoomOut (S) & 1.90 & 4.40 & 3.90 & 10.10 & - & 1.80 & 8.60 \\
        \midrule
        \multicolumn{10}{@{}l}{\emph{Classical or optimization-based functional maps}} \\
        ZoomOut~\cite{melzi2019zoomout} & \nomark & ZoomOut (S) & 6.10 & 7.50 & 7.80 & 38.40 & 33.70 & 4.00 & 29.00 \\
        Smooth Shells~\cite{eisenberger2020smoothshells} & \nomark & None & 2.50 & 4.70 & 7.60 & 36.10 & 11.80 & 1.10 & 6.30 \\
        SNK~\cite{attaiki2023snk} & \nomark & ZoomOut (S) & 1.80 & 4.70 & 5.80 & 9.10 & - & - & - \\
        DiscreteOp~\cite{ren2021discrete} & \nomark & None & 5.60 & 13.10 & - & 38.10 & 35.50 & 3.60 & 27.60 \\
        \bottomrule
    \end{tabular*}
    \vspace{-8pt}
\end{table*}

\vspace{-1pt}
\section{Experiments}
\label{sec:experiments}
\vspace{-1pt}
\subsection{Experimental Setup}
We follow ULRSSM's benchmark splits~\cite{cao2023robust}: FAUST$_r$, SCAPE$_r$, SHREC19$_r$, SMAL$_r$, TOPKIDS, and DT4D$_r$ intra- and inter-class, with point-cloud evaluation on the first three. For each evaluated source point, error is the distance along the target surface from its predicted match to its ground-truth match, divided by the square root of the target's area to remove scale dependence. We average over all evaluated correspondences per benchmark and multiply by 100. \Cref{tab:surface-results,tab:point-results} report surface and point-cloud results.

We introduce \emph{Objaverse-Animatch}, 325 pairs of poses selected from animated Objaverse assets~\cite{deitke2023objaverse}, including multiple objects, disconnected components, and complex structures. Preserved vertex order gives exact ground-truth correspondences, used only for evaluation. Error is the straight-line distance between predicted and ground-truth target points, expressed as a percentage of the target's bounding-box diagonal and averaged over all source vertices across evaluated pairs. Some methods failed to produce correspondences for certain pairs due to complex geometry and topology or large mesh sizes, with some shapes exceeding 100,000 vertices. \Cref{tab:objaverse-animatch} reports errors over each method's successful pairs and the 117 pairs successfully processed by all methods. Success counts and failure rates are reported separately.

\begin{figure*}[t]
    \centering
    \includegraphics[width=\textwidth]{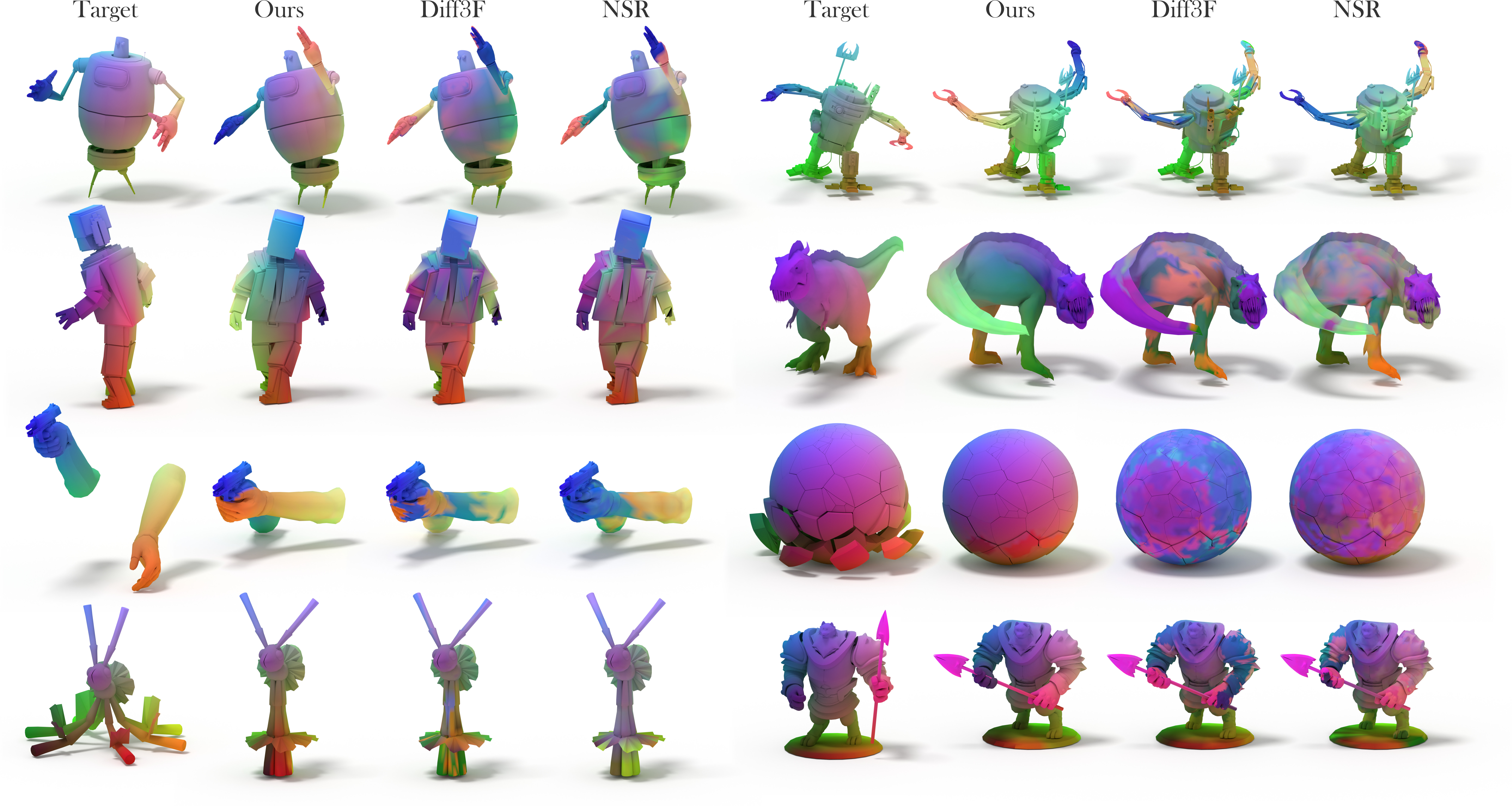}
    \par\vspace{0pt}
    \includegraphics[width=\textwidth]{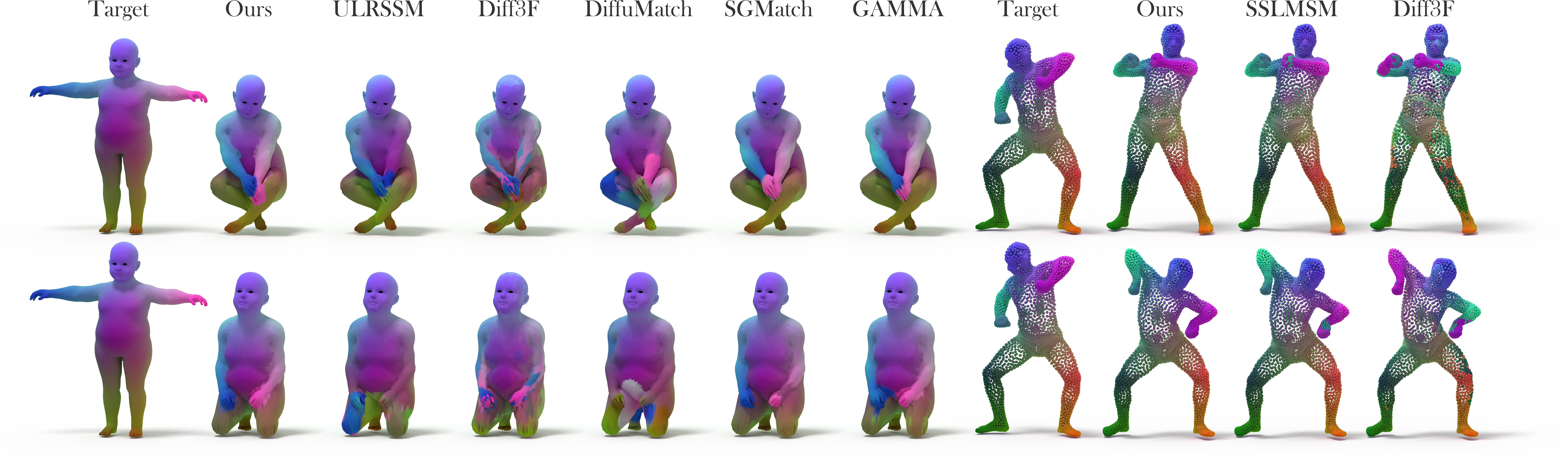}
    \vspace{-20pt}
    \caption{Qualitative comparisons on Objaverse-Animatch (top), TOPKIDS meshes with topological noise (bottom left), and point-cloud inputs (bottom right). Target colors are transferred to the source using predicted correspondences.}
    \vspace{0pt}
    \label{fig:objaverse-comparison}
    \label{fig:topkids-pointcloud-comparison}
\end{figure*}

\begin{figure*}[t]
    \centering
    \includegraphics[width=\textwidth]{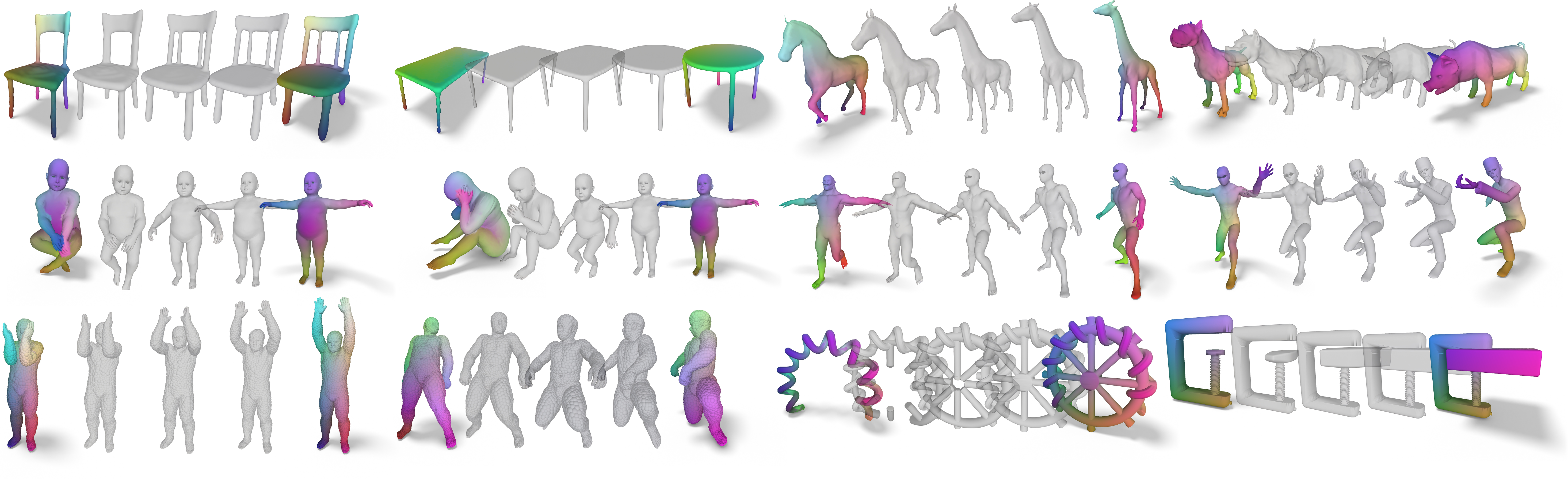}
    \vspace{-24pt}
    \caption{Generated transitions for diverse non-isometric shape pairs. Colored endpoints are the source and target renderings, gray images are intermediate video frames, and the bottom-left examples show point-cloud transitions. The two bottom-right examples demonstrate multi-object shape matching between a shape and its topologically fused interaction with another shape.}
    \label{fig:transition-examples}
    \vspace{10pt}
\end{figure*}

\Cref{fig:objaverse-comparison} shows comparisons on Objaverse-Animatch, topologically noisy TOPKIDS meshes, and point clouds. \Cref{fig:transition-examples} adds non-isometric cases, point clouds, and multi-object matching with topologically fused geometry.

\method{} uses nine $608\times608$ views in a $3\times3$ frame, $512\times512$ tracking, and six generation seeds. We evaluate the dense map after weighted fusion, rejection, and filling, plus Spec.-ICP and ZoomOut initialized independently from this map. Point-cloud spectral refinement uses the Robust Laplacian~\cite{sharp2020laplacian}.

\begin{table}[t]
    \centering
    \vspace{6pt}
    \caption{Point-cloud mean geodesic error $(\times100)$, lower is better. Inputs lack connectivity. Notation follows \cref{tab:surface-results}.}
    \vspace{-6pt}
    \label{tab:point-results}
    \scriptsize
    \setlength{\tabcolsep}{2pt}
    \begin{tabular*}{\columnwidth}{@{\extracolsep{\fill}}lclccc@{}}
        \toprule
        Method & Zero-shot & Refinement & F & S & H \\
        \midrule
        SSLMSM~\cite{cao2023multimodal} & \nomark & None & 2.40 & 4.10 & \textbf{4.50} \\
        \method{} (ours, 1 seed) & \yesmark & None & 2.84 & 4.56 & 6.93 \\
        \method{} (ours, 6 seeds) & \yesmark & None & 2.60 & 4.15 & 6.43 \\
        \method{} (ours, 6 seeds) & \yesmark & Spec.-ICP (S) & 2.14 & 3.59 & 6.06 \\
        \method{} (ours, 6 seeds) & \yesmark & ZoomOut (S) & \textbf{2.02} & \textbf{3.54} & 5.84 \\
        \bottomrule
    \end{tabular*}
    \vspace{-8pt}
\end{table}

\begin{table}[t]
    \centering
    \vspace{6pt}
    \caption{Objaverse-Animatch mean Euclidean error (lower is better). All: each method's successful pairs. Common: the 117 pairs where all methods succeeded. Success is out of 325. GT selects SGMatch's best of three checkpoints per pair. Seeds follow \cref{tab:surface-results}.}
    \vspace{-6pt}
    \label{tab:objaverse-animatch}
    \scriptsize
    \setlength{\tabcolsep}{2pt}
    \begin{tabular*}{\columnwidth}{@{\extracolsep{\fill}}lcccc@{}}
        \toprule
        Method & All $\downarrow$ & Common $\downarrow$ & Success & Fail (\%) \\
        \midrule
        NSR~\cite{du2025hnsr} & 8.49 & 9.40 & \textbf{325} & \textbf{0} \\
        Diff3F~\cite{dutt2024diff3f} & 8.61 & 9.30 & \textbf{325} & \textbf{0} \\
        SGMatch~\cite{ye2026sgmatch} & 8.73 & 8.75 & 222 & 31.69 \\
        DenseMatcher~\cite{zhu2025densematcher} & 23.05 & 22.49 & 164 & 49.54 \\
        DiffuMatch~\cite{pierson2025diffumatch} & 23.30 & 19.41 & 297 & 8.62 \\
        FM (WKS)~\cite{ovsjanikov2012functional,aubry2011wave} & 25.01 & 23.56 & 298 & 8.31 \\
        FM + ZoomOut~\cite{ovsjanikov2012functional,melzi2019zoomout} & 25.08 & 23.86 & 298 & 8.31 \\
        \midrule
        \method{} (ours, 1 seed) & 3.30 & 5.15 & \textbf{325} & \textbf{0} \\
        \method{} (ours, 6 seeds) & \textbf{3.12} & \textbf{4.80} & \textbf{325} & \textbf{0} \\
        \bottomrule
    \end{tabular*}
    \vspace{-1pt}
\end{table}

\subsection{Ablation Studies}
\vspace{0pt}
\paragraph{Fusion weighting.}
We ablate each observation-weighting factor in the medoid computation, individually and jointly, across all benchmarks in \cref{tab:fusion-ablation}. Each factor improves over unweighted fusion, and combining all three gives the best results in nine of ten benchmark groups.

\vspace{-9pt}
\paragraph{Target rotation.}
Our DINO-based alignment addresses relative rotation but leaves the target's absolute orientation unchanged. Unusual orientations, such as upside-down humans, may challenge the video model's learned prior, producing implausible transitions and inaccurate correspondences. Despite increased error under random target rotations (\cref{tab:target-rotation-ablation}), \method{} still outperforms several correspondence-trained methods on TOPKIDS. On Objaverse-Animatch, it remains ahead of all evaluated baselines in \cref{tab:objaverse-animatch}. Spectral refinement performs poorly on Objaverse-Animatch even before rotation, consistent with the weak performance of spectral baselines on this dataset.

\vspace{-8pt}
\paragraph{Video length.}
We vary generated video length from 5 to 65 frames on 525 pairs across six benchmarks (\cref{tab:video-length-ablation}). Error drops sharply up to 17 frames, with smaller, non-monotonic gains thereafter.

\vspace{-8pt}
\paragraph{Seed count.}
Each $k$-seed subset of six runs yields a separately evaluated fused map. We average these map errors for each $k$. Gains are largest from one to two seeds (\cref{tab:seed-count-ablation}).

\begin{table}[t]
    \centering
    \vspace{6pt}
    \caption{Video-generation ablation (\method{} seed 0, no spectral refinement). Mean Euclidean error for Objaverse-Animatch and mean geodesic error for the other benchmarks ($\times100$). Lower is better.}
    \label{tab:no-video-ablation}
    \vspace{-2pt}
    \scriptsize
    \setlength{\tabcolsep}{2pt}
    \newcommand{\gtmAblationHeader}[1]{{\fontsize{6.5}{8}\selectfont #1}}
    \begin{tabular*}{\columnwidth}{@{\extracolsep{\fill}}lcccc@{}}
        \toprule
        \gtmAblationHeader{Dataset} & \gtmAblationHeader{RoMa v2} & \gtmAblationHeader{Cross-fade + track} & \gtmAblationHeader{Endpoints + track} & \gtmAblationHeader{\method{} (ours)} \\
        \midrule
        \multicolumn{5}{@{}l}{\emph{Surface}} \\
        FAUST$_r$ & 11.83 & 19.56 & 9.89 & \textbf{2.16} \\
        SCAPE$_r$ & 12.99 & 19.18 & 15.55 & \textbf{2.66} \\
        SHREC19$_r$ & 14.31 & 23.46 & 15.06 & \textbf{4.27} \\
        SMAL$_r$ & 13.31 & 26.40 & 14.84 & \textbf{2.76} \\
        TOPKIDS & 15.48 & 21.07 & 17.59 & \textbf{2.22} \\
        DT4D$_r$ intra & 7.77 & 16.89 & 7.23 & \textbf{1.90} \\
        DT4D$_r$ inter & 20.14 & 28.22 & 18.81 & \textbf{4.24} \\
        Objaverse-Animatch & 5.06 & 9.13 & 6.40 & \textbf{3.33} \\
        \midrule
        \multicolumn{5}{@{}l}{\emph{Point cloud}} \\
        FAUST$_r$ & 12.95 & 19.29 & 12.24 & \textbf{2.89} \\
        SCAPE$_r$ & 17.32 & 20.10 & 16.86 & \textbf{4.56} \\
        SHREC19$_r$ & 18.45 & 24.85 & 17.68 & \textbf{6.91} \\
        \bottomrule
    \end{tabular*}
    \vspace{0pt}
\end{table}

\vspace{-10pt}
\paragraph{Video generation.}
Generated videos outperform RoMa v2~\cite{edstedt2025romav2} matching, cross-fading, and tracking only the first and last frames (\cref{tab:no-video-ablation}). Cross-fading also underperforms this two-frame baseline, supporting the value of generated motion beyond additional frames.

\section{Discussion and Limitations}
\label{sec:discussion}

\vspace{-2pt}
\paragraph{Discussion.}
Our results show that video-based correspondence performs on par with correspondence-trained methods and outperforms them in several settings, particularly on complex shapes and topologically noisy inputs. Simply pairing a video model with a point tracker is insufficient: combining multi-view observations, camera geometry, and tracker confidence with diverse transitions across generation seeds substantially improves correspondence quality. This allows the video model's spatiotemporal prior to translate into generalization to complex, near-in-the-wild shapes, enabling competitive zero-shot matching where diverse, annotated 3D training data are scarce.

An interesting contrast emerges with Diff3F, another zero-shot method. While \method{} performs well on both standard benchmarks and Objaverse-Animatch, Diff3F performs poorly on the standard benchmarks yet ranks among the strongest baselines on Objaverse-Animatch. Its poor performance on standard benchmarks is also reported in UniMatch and GAMMA~\cite{xiao2026unimatch,liu2026gamma}. One possible explanation is that renderings of standard benchmark shapes are less aligned with the training distribution of Diff3F's image-based priors. Another is that the video model's spatiotemporal prior provides richer correspondence cues through motion and deformation, allowing \method{} to establish matches even when static appearance offers limited evidence. These explanations are not mutually exclusive.

\begin{table}[t]
    \centering
    \caption{Fusion weighting after rejection and filling, without spectral refinement. Mean geodesic error ($\times100$), lower is better. Factors are defined in \cref{sec:fusion}. Bold marks row minima.}
    \vspace{-6pt}
    \label{tab:fusion-ablation}
    \scriptsize
    \setlength{\tabcolsep}{2pt}
    \begin{tabular*}{\columnwidth}{@{\extracolsep{\fill}}lccccc@{}}
        \toprule
        Dataset & Unweigh. & $q_o$ only & $c_o$ only & $r_o$ only & All three \\
        \midrule
        \multicolumn{6}{@{}l}{\emph{Surface}} \\
        FAUST$_r$ & 2.1696 & 2.1243 & 2.1349 & 2.1037 & \textbf{2.0492} \\
        SCAPE$_r$ & 2.6348 & 2.5829 & 2.6142 & 2.5654 & \textbf{2.5234} \\
        SHREC19$_r$ & 4.2285 & 4.2079 & 4.1913 & 4.2206 & \textbf{4.1710} \\
        SMAL$_r$ & 2.4926 & 2.4486 & 2.4745 & 2.4453 & \textbf{2.3962} \\
        TOPKIDS & 2.1995 & 2.1376 & 2.1885 & 2.0933 & \textbf{2.0466} \\
        DT4D$_r$ intra & 1.9047 & 1.8593 & 1.8946 & 1.8370 & \textbf{1.8045} \\
        DT4D$_r$ inter & 4.0611 & 4.0227 & 4.0390 & 4.0229 & \textbf{3.9957} \\
        \midrule
        \multicolumn{6}{@{}l}{\emph{Point cloud}} \\
        FAUST$_r$ & 2.6860 & 2.6563 & 2.6753 & 2.6292 & \textbf{2.6037} \\
        SCAPE$_r$ & 4.2402 & 4.2031 & 4.2286 & \textbf{4.1425} & 4.1452 \\
        SHREC19$_r$ & 6.5517 & 6.5196 & 6.5467 & 6.4568 & \textbf{6.4345} \\
        \bottomrule
    \end{tabular*}
    \vspace{-2pt}
\end{table}

\begin{table}[t]
    \centering
    \caption{Target-rotation robustness: mean error before$\rightarrow$after random target rotation. Lower is better.}
    \vspace{-6pt}
    \label{tab:target-rotation-ablation}
    \scriptsize
    \setlength{\tabcolsep}{3pt}
    \begin{tabular*}{\columnwidth}{@{\extracolsep{\fill}}lccc@{}}
        \toprule
        Dataset & Dense & Spec.-ICP & ZoomOut \\
        \midrule
        Objaverse-Animatch & 3.12$\rightarrow$5.05 & 19.84$\rightarrow$20.44 & 20.32$\rightarrow$20.87 \\
        TOPKIDS & 2.05$\rightarrow$4.54 & 1.81$\rightarrow$4.14 & 2.73$\rightarrow$4.58 \\
        DT4D$_r$ intra & 1.80$\rightarrow$3.19 & 1.02$\rightarrow$2.23 & 0.90$\rightarrow$2.00 \\
        \bottomrule
    \end{tabular*}
    \vspace{-5pt}
\end{table}

\begin{table}[t]
    \centering
    \caption{Video-length ablation: mean error with one seed and no spectral refinement. Lower is better.}
    \label{tab:video-length-ablation}
    \vspace{-6pt}
    \scriptsize
    \setlength{\tabcolsep}{1pt}
    \begin{tabular*}{\columnwidth}{@{\extracolsep{\fill}}rcccccc@{}}
        \toprule
        Frames & SMAL$_r$ & \shortstack{Objaverse-\\Animatch} & FAUST$_r$ & SCAPE$_r$ & \shortstack{DT4D$_r$\\inter} & TOPKIDS \\
        \midrule
        5 & 26.501 & 7.590 & 17.729 & 20.462 & 25.308 & 20.176 \\
        9 & 15.137 & 5.758 & 8.037 & 13.241 & 13.124 & 13.685 \\
        13 & 7.032 & 4.001 & 3.599 & 6.629 & 7.039 & 6.334 \\
        17 & 4.679 & 3.539 & 2.620 & 4.416 & 4.956 & 3.399 \\
        25 & 3.962 & 3.625 & 2.693 & 3.888 & 5.243 & 2.879 \\
        33 & 3.638 & 3.205 & 2.474 & 3.947 & 5.152 & 2.747 \\
        41 & 3.456 & 3.224 & \textbf{2.441} & 3.821 & 4.885 & 2.524 \\
        53 & 3.370 & 3.034 & 2.466 & 4.050 & \textbf{4.447} & 2.482 \\
        65 & \textbf{3.341} & \textbf{2.876} & 2.455 & \textbf{3.814} & 4.478 & \textbf{2.475} \\
        \bottomrule
    \end{tabular*}
    \vspace{-1pt}
\end{table}

\begin{table}[t]
\centering
\caption{Seed-count ablation without spectral refinement. Mean error ($\times100$), using the metrics in \cref{tab:no-video-ablation}. Lower is better.}
\label{tab:seed-count-ablation}
\vspace{-6pt}
\scriptsize
\renewcommand{\arraystretch}{0.95}
\setlength{\tabcolsep}{1pt}
\begin{tabular*}{\columnwidth}{@{\extracolsep{\fill}}lcccccc@{}}
\toprule
Dataset / seeds & 1 & 2 & 3 & 4 & 5 & 6 \\
\midrule
\multicolumn{7}{@{}l}{\emph{Surface}} \\
FAUST$_r$ & 2.1724 & 2.0999 & 2.0745 & 2.0596 & 2.0532 & \textbf{2.0492} \\
SCAPE$_r$ & 2.7140 & 2.6072 & 2.5688 & 2.5473 & 2.5350 & \textbf{2.5234} \\
SHREC19$_r$ & 4.3332 & 4.2347 & 4.2064 & 4.1888 & 4.1799 & \textbf{4.1710} \\
SMAL$_r$ & 2.7065 & 2.5239 & 2.4643 & 2.4318 & 2.4131 & \textbf{2.3962} \\
TOPKIDS & 2.1952 & 2.1149 & 2.0827 & 2.0645 & 2.0574 & \textbf{2.0466} \\
DT4D$_r$ intra & 1.9227 & 1.8519 & 1.8291 & 1.8177 & 1.8123 & \textbf{1.8045} \\
DT4D$_r$ inter & 4.2690 & 4.1113 & 4.0539 & 4.0252 & 4.0047 & \textbf{3.9957} \\
Objaverse-Animatch & 3.2997 & 3.1906 & 3.1573 & 3.1351 & 3.1309 & \textbf{3.1224} \\
\midrule
\multicolumn{7}{@{}l}{\emph{Point cloud}} \\
FAUST$_r$ & 2.8424 & 2.6968 & 2.6500 & 2.6258 & 2.6111 & \textbf{2.6037} \\
SCAPE$_r$ & 4.5583 & 4.3282 & 4.2400 & 4.1946 & 4.1662 & \textbf{4.1452} \\
SHREC19$_r$ & 6.9307 & 6.6487 & 6.5548 & 6.5039 & 6.4640 & \textbf{6.4345} \\
\bottomrule
\end{tabular*}
\vspace{-3pt}
\end{table}

\vspace{-8pt}
\paragraph{Limitations.}
\method{} relies on the video model to generate a transition that preserves semantic part identities between the shapes. However, a visually plausible transition does not necessarily provide a semantically correct correspondence: parts may disappear, merge, or change roles, and accurate tracking cannot resolve these errors. This dependence on generated motion makes unusual orientations and complex cross-category matching particularly challenging, since the model must infer how structurally different parts should transition into one another. Methods that lift semantic image features to 3D can instead establish matches without requiring a plausible motion between the shapes, potentially offering greater flexibility in such cases. A promising direction is to extract semantic features from the video model's internal activations and lift them to 3D, combining semantic similarity with the temporal cues used by \method{}.

\vspace{-1pt}
\section{Conclusions}
\label{sec:conclusion}
Can spatiotemporal priors learned by 2D foundation models without explicit 3D information solve in-the-wild 3D tasks? Focusing on the core 3D task of dense shape matching, we show how correspondences can be recovered as a by-product of temporal coherence in video generation.
We introduce \method{}, a zero-shot framework that tracks points through generated transitions between rendered source and target shapes, translating temporal relationships in 2D video into explicit 3D correspondences. By drawing on broad visual and motion priors learned from diverse objects in uncurated video data, our method generalizes to complex 3D shapes without correspondence-specific training. The limited availability of diverse, annotated 3D data makes these generic priors a particularly valuable resource. We hope this work encourages further exploration of how temporal priors learned from 2D video capture 3D structure and can be repurposed for a broader range of geometric tasks.


\clearpage

\let\cvprsection\gtmOriginalSection
\let\cvprsubsection\gtmOriginalSubsection
\captionsetup[table]{skip=\gtmOriginalCaptionSkip}
\setlength{\textfloatsep}{\gtmOriginalTextFloatSep}
\setlength{\dbltextfloatsep}{\gtmOriginalDblTextFloatSep}
\raggedbottom

\section*{LLM Usage Statement}
We used large language models from Anthropic (Claude) and OpenAI (ChatGPT) to assist
with writing and editing the text of this paper, and as coding assistants
during the implementation of our method and experiments. All LLM-generated
text was reviewed and revised by the authors, and all generated code was
inspected, tested, and verified by the authors.
Our method itself uses a pretrained video generation model (Wan2.2) as a core
component. Consequently, some figures contain outputs of our pipeline,
including generated video frames and correspondence-based color transfer
computed from generated videos. These outputs are reported as experimental
results and were not edited with generative tools. All figures were designed
and assembled by the authors, and no generative AI tools were used to create
or alter figure content beyond running our method. The authors take full
responsibility for the content of this paper.

\ifdefined\nolinenumbers\nolinenumbers\fi
{
    \small
    \sloppy
    \bibliographystyle{ieeenat_fullname}
    \bibliography{main}
}

\clearpage
\appendix
\setcounter{algorithm}{0}
\renewcommand{\thealgorithm}{S\arabic{algorithm}}
\setcounter{table}{0}
\renewcommand{\thetable}{S\arabic{table}}
\makeatletter
\renewcommand{\theHalgorithm}{supp.\arabic{algorithm}}
\renewcommand{\theHtable}{supp.\arabic{table}}
\makeatother
\setcounter{topnumber}{4}
\setcounter{dbltopnumber}{3}
\setcounter{totalnumber}{6}
\renewcommand{\topfraction}{0.95}
\renewcommand{\dbltopfraction}{0.95}
\renewcommand{\textfraction}{0.05}
\renewcommand{\floatpagefraction}{0.85}
\renewcommand{\dblfloatpagefraction}{0.85}
\setlength{\stripsep}{10pt plus 2pt minus 2pt}

\section*{Supplementary Material}
\addcontentsline{toc}{section}{Supplementary Material}

Additional results, including generated multi-view videos, tracking visualizations, and failure cases across several benchmarks, are available on our project page: \mbox{\url{https://royvelich.github.io/gtm}}. This supplement presents implementation details in the same order as the main paper, followed by additional ablations and evaluation. Additional qualitative results appear at the end.

\section{Method Details}
\label{sec:supp-method}

\subsection{Problem and Overview}
As in the main paper, $Y$ is the source, $X$ is the target, and $p(i)$ is the target index assigned to source point $y_i$. The map is directed and need not be one-to-one. We use centered and scaled copies of the shapes for rendering. The original point indices are preserved, so the predicted map can be evaluated on the original shapes. Ground-truth correspondences are used only for evaluation.

\subsection{Orient}
\label{sec:supp-orientation}

\paragraph{Centering and scale.}
For each shape with points $V=(v_i)$, we compute its centroid $\mu$ and the largest distance $\rho$ from the centroid. We use
\[
    \begin{aligned}
    \mu&=\frac{1}{|V|}\sum_i v_i,\qquad
    \rho=\max_i\|v_i-\mu\|_2,\\
    \bar v_i&=\frac{v_i-\mu}{\max(\rho,10^{-8})}.
    \end{aligned}
\]
Here, $\bar v_i$ is the centered and scaled position of the original point $v_i$. Each shape is normalized separately. These coordinate changes preserve point order and do not change the geometry used to measure benchmark errors.

\paragraph{Rotation search.}
We keep the target fixed and search for a source rotation for each ordered pair. We use 128 Fibonacci directions and four roll angles, $0^\circ$, $90^\circ$, $180^\circ$, and $270^\circ$. Adding the identity gives 513 candidate rotations. For each candidate, we render the source and target from the same 16 Fibonacci comparison views. In each rendered image, we compute the axis-aligned bounding box of the shape's silhouette and expand its shorter dimension to obtain a square crop. We enlarge the square's side length by 15\% and resize the crop to $224\times224$ pixels. Cropping removes excess background and makes the shape occupy more of the encoder's input, so its features focus on the shape rather than empty image regions. A square crop avoids distortion during resizing. The 15\% expansion keeps the silhouette away from the image edges. We crop the source and target images separately. DINOv3 ViT-B/16 encodes each cropped image into a single feature vector, its CLS token, which summarizes the image. We normalize each vector and compare the source and target vectors from the same camera view using cosine similarity. Averaging these similarities over the 16 views gives one score for each candidate rotation. The candidate with the highest score is selected, without further rotation fitting.

\paragraph{Point-cloud inputs.}
For point-cloud inputs, we render a small gray sphere at each input point for rotation search, camera selection, and video generation. Sphere radii depend on nearby point spacing, as described below, and we use shading and depth ordering to form the images without mesh faces. Each sphere retains its point index so that visible pixels can be mapped back to the input points. We apply the same rotation-search procedure described above for meshes to the rendered point-cloud images.

Algorithm~\ref{alg:supp-orientation} summarizes the search. The target features are computed once and reused for all source rotations.

\begin{algorithm}[H]
\caption{Orienting the source toward the fixed target.}
\label{alg:supp-orientation}
\footnotesize
\begin{algorithmic}[1]
\Require Normalized source $Y$ and target $X$
\Ensure Selected source rotation $R^\star$
\State Form 513 rotations from 128 directions, four rolls, and the identity
\State Choose 16 shared comparison views $\mathcal V$
\State Render $X$, crop each view, and extract normalized DINOv3 features $f_v^X$
\ForAll{candidate rotations $R$}
    \State Render $R(Y)$ from $\mathcal V$ and apply the same crop and feature procedure
    \State $s(R)\gets |\mathcal V|^{-1}\sum_{v\in\mathcal V}\langle f_v^{R(Y)},f_v^X\rangle$
\EndFor
\State $R^\star\gets\arg\max_R s(R)$
\State \Return $R^\star$ and keep $X$ unchanged
\end{algorithmic}
\end{algorithm}

\subsection{Render}
\label{sec:supp-render}

\paragraph{Choosing nine views.}
We construct 128 Fibonacci camera directions and remove those whose absolute elevation exceeds $45^\circ$, excluding extreme top and bottom views. These candidates are separate from the 16 views used to score orientation. For each remaining direction, we render both shapes into $416\times416$ test images to determine which points can be seen from that direction. These images are used only to select cameras. The final images passed to the video model use $608\times608$ pixels per view.

Each test camera has a $60^\circ$ field of view. This is the default field of view in PyTorch3D's \texttt{FoVPerspectiveCameras}, which our renderer uses.\footnote{\href{https://pytorch3d.readthedocs.io/en/latest/modules/renderer/cameras.html\#pytorch3d.renderer.cameras.FoVPerspectiveCameras}{PyTorch3D perspective camera documentation.}} We use the same camera distance for both shapes and all candidate views.

We then choose cameras one at a time. At the first step, we choose the view that shows the largest combined fraction of source and target points. At each later step, we count only points that have not appeared in any previously selected view. We give the two shapes equal weight by dividing each count by that shape's total number of points. We stop after nine views. Algorithm~\ref{alg:supp-views} gives the selection procedure.

\paragraph{Measuring visibility.}
Alongside each test image, we store the index of the input point assigned to every foreground pixel. For a mesh, the renderer first finds the closest triangle at that pixel. It assigns the pixel to the triangle vertex with the largest barycentric weight, meaning the vertex that contributes most to that pixel's position within the triangle. A vertex counts as visible if its index appears in at least one pixel. For a point cloud, each visible sphere pixel stores the index of the point at its center. A point counts as visible if any pixel of its sphere remains visible after accounting for other spheres in front of it. In both cases, hidden points and points that receive no pixels at this resolution do not contribute to the view's coverage.

\begin{algorithm}[H]
\caption{Selecting views for a shape pair.}
\label{alg:supp-views}
\footnotesize
\begin{algorithmic}[1]
\Require Oriented source $Y$, target $X$, and candidate views $\mathcal V$
\Ensure Nine ordered views $\mathcal S$
\State Find visible point sets $A_v\subseteq Y$ and $B_v\subseteq X$ for each $v\in\mathcal V$
\State $\mathcal S,A,B\gets\varnothing,\varnothing,\varnothing$
\For{$t=1,\ldots,9$}
    \State $v^*\gets\arg\max_{v\in\mathcal V\setminus\mathcal S}\bigl(|A_v\setminus A|/|Y|+|B_v\setminus B|/|X|\bigr)$
    \State Append $v^*$ to $\mathcal S$
    \State $A\gets A\cup A_{v^*}$ and $B\gets B\cup B_{v^*}$
\EndFor
\State \Return $\mathcal S$
\end{algorithmic}
\end{algorithm}

\paragraph{Camera distance.}
For the source and target multi-view frames used as the start and end frames of video generation, we move the cameras far enough from the origin to fit the input points in every selected view. All nine cameras use the same distance $d$, and the source and target use this same camera arrangement. This keeps the camera distance fixed between the source and target images.

To see how the distance is chosen, consider a camera at $du$ looking toward the origin, where $u$ is a unit direction. For an input point $q$, define
\[
    a=q^\top u,\qquad b=\|q-(q^\top u)u\|_2.
\]
The viewing axis is the line connecting the camera and the origin. Here, $a$ is the point's position along this line, measured from the origin and positive toward the camera. The value $b$ is the shortest, perpendicular distance from the point to this line. Since the camera is at distance $d$ from the origin, the point's depth relative to the camera is $d-a$. These two distances form the legs of a right triangle, so $b/(d-a)$ is the tangent of the angle between the viewing axis and the ray from the camera to the point.

We require this angle to be at most $\theta/2$, where $\theta=60^\circ$ is the camera's field of view. This fits the points inside a circular viewing cone contained in the square image. The condition is
\[
    \frac{b}{d-a}\leq\tan(\theta/2).
\]
Rearranging gives the required camera distance
\[
    \begin{aligned}
    d&\geq a+\frac{b}{\tan(\theta/2)}\\
     &=q^\top u+\frac{\|q-(q^\top u)u\|_2}{\tan(\theta/2)}.
    \end{aligned}
\]
The inequality says that the camera must be far enough back to keep the point inside the allowed angle. Points farther from the viewing axis require a larger distance. Moving the camera back increases $d-a$ and makes each point appear closer to the image center.

We compute this requirement for every input point of both shapes and each of the nine selected directions, then use the largest value as the shared distance. The fitted distance can vary between pairs and camera configurations. Within each configuration, all cameras lie on a sphere of radius $d$.

\paragraph{Layout and appearance.}
We render the nine views at $608\times608$ pixels each, without blur or antialiasing, and arrange them in a $3\times3$ grid to form an $1824\times1824$ frame. The source and target frames share the same camera directions, distance, and ordering of views in the grid. Meshes are rendered with constant gray albedo $(0.7,0.7,0.7)$ against a gray background $(0.35,0.35,0.35)$, with the light following the camera and ambient strength 0.3, diffuse strength 0.7, and gamma 0.7.

\paragraph{Point size.}
\label{sec:supp-point-size}
Each input point is rendered as a sphere whose size depends on local point spacing. For each point $i$, we average the distances to its three nearest other points to obtain $a_i$. We then take the median of these averages across all points in the shape, denoted by $\widetilde a$, and set the sphere radius to
\[
    r_i=1.4\,\operatorname{clip}(a_i,0.4\widetilde a,3.0\widetilde a).
\]
Here, clipping keeps $a_i$ between $0.4\widetilde a$ and $3.0\widetilde a$, preventing unusually small or large spheres in dense or sparse regions. Every rendered sphere keeps the index of its original point. This lets us map a tracked pixel back to an input point without using mesh connectivity.

\subsection{Generate}
\label{sec:supp-generate}
We use frozen Wan2.2 I2V-A14B with the LightX2V distilled high-noise and low-noise experts. Generation uses four denoising steps, BF16 weights, an expert boundary of 0.9, and no classifier-free guidance. We do not use FP8 inference or train additional weights. The flow shift is 8 for meshes and 5 for point clouds. We generate six videos per pair with seeds $0,1,2,3,4,5$.

\paragraph{Video length.}
For both meshes and point clouds, we generate 53-frame videos and track all frames in lossless form. Compressed videos are used only for visualization.

\paragraph{Text prompt.}
The point-cloud prompt is \emph{Slow motion video of a 3D rendered character very gradually morphing from one pose to another against a plain black background. Extremely smooth, slow, continuous deformation with tiny incremental changes between each frame. The motion is spread evenly across every frame. No sudden jumps or abrupt transitions. Static background, no camera motion. Cinematic slow motion.} For meshes, we append \emph{Matte grey clay, soft even lighting.} The prompt retains the phrase ``black background'' although the rendered background is gray.

\subsection{Track}
\label{sec:supp-track}

\paragraph{Starting pixels.}
For each view, the renderer stores an image of point indices, with $-1$ for background. We track one representative pixel for every source point visible in that view. For meshes, a visible triangle can cover many pixels, but each pixel is assigned to one of its three vertices using the largest barycentric weight. Several pixels can therefore receive the same vertex index. For point clouds, the sphere rendered at an input point can cover several pixels, all carrying that point's index. For each source point, we collect the pixels carrying its index by scanning the image row by row, from left to right within each row. We use the middle pixel in this list as the tracking start. If the list has an even number of pixels, we choose the later of the two middle entries. A source point visible in several views is tracked once in each view. Points invisible in all views receive matches later through the filling step.

\paragraph{Tracking and target assignment.}
We track each cell separately using frozen TAPNext++ at an internal resolution of $512\times512$ pixels. Each tracking query specifies the starting pixel of one visible source point in the first frame. We process these queries in groups of 1024. The tracker returns positions in the original $608\times608$ cell coordinates. Alongside each rendered target view, we store a point-index image that records the target vertex or input point assigned to each foreground pixel. We read the index at the track's final pixel to obtain a candidate target match. A track ending outside the image or on the background supplies no candidate. Each valid observation stores its source point, target point, view, generation seed, final pixel, and final visibility logit.

Algorithm~\ref{alg:supp-track} shows how a tracked pixel becomes a candidate 3D match. Invalid endpoints are discarded before fusion.

\begin{algorithm}[H]
\caption{Tracking and lifting candidate matches.}
\label{alg:supp-track}
\footnotesize
\begin{algorithmic}[1]
\Require Generated videos and source and target point-index images $L_v^Y,L_v^X$
\Ensure Observation sets $\mathcal O_i$ for source points
\State Initialize all $\mathcal O_i$ to empty sets
\ForAll{generation seeds $s$ and views $v$}
    \State Extract the per-view video
    \State Choose one starting pixel for each source index appearing in $L_v^Y$
    \State Track these pixels in groups of 1024 queries
    \ForAll{tracked source points $i$}
        \State Read final pixel $u_T$ and visibility logit $\ell$
        \If{$u_T$ is inside the image and $L_v^X(u_T)\geq0$}
            \State $j\gets L_v^X(u_T)$
            \State Add $(j,v,s,u_T,\ell)$ to $\mathcal O_i$
        \EndIf
    \EndFor
\EndFor
\State \Return all observation sets $\mathcal O_i$
\end{algorithmic}
\end{algorithm}

\subsection{Match}
\label{sec:supp-match}

\paragraph{Pooling observations.}
For each source point, we combine raw observations from all views and seeds before selecting a match. We do not average per-seed maps. We retain observations with positive final visibility logits. If none have a positive logit, we retain all valid target landings. If several observations predict the same target point, their weights are added when selecting the final match.

\paragraph{Confidence and camera correction.}
For each observation $o$, we convert the tracker's final visibility logit $\ell_o$ into a confidence weight $q_o=\operatorname{sigmoid}(\ell_o)$ between 0 and 1. A higher value means that the tracker predicts the point is more likely to be visible in the final frame. This does not guarantee that the proposed match is correct.

Nearby cameras can provide similar evidence, so we reduce their individual weights to prevent a group of similar views from dominating the match. We measure camera similarity by
\[
    k_{\mathrm{ang}}(\theta)=
    \exp\!\left(-\frac{\theta^2}{2\sigma_c^2}\right),
    \qquad \sigma_c=30^\circ.
\]
The similarity is 1 for identical viewing directions and decreases as their angle grows. As in the main paper, let $\widetilde{\mathcal O}_{i,s}$ contain the retained observations of source point $y_i$ from generation seed $s$. For an observation $o$ in this set, the camera correction is
\[
    c_o=
    \frac{1}{\displaystyle
    \sum_{o'\in\widetilde{\mathcal O}_{i,s}}
    k_{\mathrm{ang}}(\theta_{oo'})}.
\]
Here, $\theta_{oo'}$ is the angle between the viewing directions of observations $o$ and $o'$. The sum includes $o$ itself, which contributes $k_{\mathrm{ang}}(0)=1$. Several nearby views make the sum larger and reduce $c_o$, while an isolated view receives a correction close to 1.

\paragraph{Reprojection agreement.}
A proposed target point should agree with tracks of the same source point from other views. For an observation $o$ proposing target point $x_{j_o}$, we project this 3D point into another target view using its camera. We then measure the pixel distance $d_{oo'}$ between this projection and the final tracked pixel of observation $o'$ in that view. A small distance means that the two observations support the same target location.

We compare only with retained observations of the same source point from different viewpoints where $x_{j_o}$ is visible. These observations may come from any generation seed and form the set $\mathcal C_o$. We convert each pixel distance into an agreement score,
\[
    k_{\mathrm{pix}}(d)=0.1+0.9\exp\!\left[
    -\frac{1}{2}\left(\frac{d}{0.02H}\right)^2\right],
    \qquad H=608.
\]
The Gaussian term gives high scores to small errors and decreases smoothly as the distance grows, allowing for small tracking and pixel-localization errors. Its scale is $0.02H$, or 2\% of the view height, which equals 12.16 pixels here. The multiplier 0.9 makes the score equal to 1 when the projection and tracked pixel coincide. The floor of 0.1 limits the penalty from disagreement, so imperfect tracks in other views can reduce a candidate's weight without removing it entirely.

We average these scores, giving more influence to comparison observations with higher confidence and less camera redundancy,
\[
    r_o=\frac{\sum_{o'\in\mathcal C_o}q_{o'}c_{o'}k_{\mathrm{pix}}(d_{oo'})}
    {\sum_{o'\in\mathcal C_o}q_{o'}c_{o'}}.
\]
The main paper presents reprojection agreement as a general sum of agreement contributions. In our implementation, each contribution includes the comparison's confidence, camera correction, and normalization over $\mathcal C_o$, giving the weighted average above. Here, $k_{\mathrm{pix}}$ denotes only the distance-dependent part of that contribution. This weighted average is the definition used in our weighted-fusion evaluations.

Thus, $r_o$ stays close to 1 when other views support the candidate and decreases when they disagree. If no valid comparison is available, we set $r_o=1$ and leave its weight unchanged. The final observation weight is $w_o=q_oc_or_o$.

\paragraph{Selecting and completing matches.}
We choose the weighted medoid in Eq.~\eqref{eq:target-medoid}. It is always one of the observed target points. Ties are resolved by target index. For each initially matched source point, we find its 64 nearest neighbors among the other initially matched source points and compare its target match with theirs using the local rejection rule from the main paper. We decide which matches to reject before removing any of them, so all checks use the same initial matches. Missing and rejected assignments copy the match of their nearest surviving source point. Direct support is measured before this filling step. A complete map does not mean that every source point was directly tracked.

Algorithm~\ref{alg:supp-match} puts weighting, match selection, rejection, and filling in their execution order.

\begin{algorithm}[H]
\caption{Combining observations into a dense map.}
\label{alg:supp-match}
\footnotesize
\begin{algorithmic}[1]
\Require Source and target points and observation sets $\mathcal O_i$
\Ensure Dense map $p$ or a reported pair failure
\State Initialize every $\hat p(i)$ as unmatched
\ForAll{source points $i$ with observations}
    \State Retain observations with positive final visibility logits, or all if none are positive
    \State Compute confidence $q_o$ and camera correction $c_o$ for each retained observation
    \State Compute reprojection agreement $r_o$ across other valid views
    \State Set $w_o\gets q_oc_or_o$
    \State Select $\hat p(i)$ as the weighted target-space medoid in Eq.~\eqref{eq:target-medoid}
\EndFor
\If{more than 64 source points are initially matched}
    \State Compute every local rejection decision from $\hat p$ using the same initial neighbors
    \State Apply all rejections together
\EndIf
\If{no match survives}
    \State Report a pair failure
\Else
    \State Fill each unmatched point from its nearest surviving source point
    \State \Return the completed map $p$
\EndIf
\end{algorithmic}
\end{algorithm}

\paragraph{Optional spectral refinement.}
We optionally refine the completed dense map $p$ using either Spec.-ICP or ZoomOut. We evaluate them separately, starting both from the same map. Each method represents the correspondence using spectral basis functions, which are eigenfunctions of each shape's Laplace-Beltrami operator. Let $\Phi_Y$ and $\Phi_X$ contain the source and target basis functions, orthonormal with respect to their mass matrices. We initialize the functional map as
\[
    C_{XY}=\Phi_Y^\top M_Y\Phi_X[p,:].
\]
Here, $M_Y$ contains the source point weights, and $\Phi_X[p,:]$ selects the target basis values at the points matched by $p$.

Spec.-ICP uses 200 basis functions and performs one update. ZoomOut starts with 100 basis functions and increases this number by five per step until it reaches 200. To compute the bases for meshes, we use the cotangent Laplacian and assign each vertex one third of the total area of its adjacent triangles. For point clouds, we use the Robust Laplacian. We compute these on the original benchmark geometry. The normalized copies used for rendering are separate. Spectral bases are needed only for this optional refinement.

\section{Additional Ablations and Evaluation}
\label{sec:supp-additional-ablations}

\subsection{Evaluation Settings}
\label{sec:supp-evaluation}

\paragraph{Error measures.}
For the standard benchmarks, we measure the distance along the target surface from the predicted match to the ground-truth match and divide by the square root of the target area. The scorer reads precomputed distances on unit-area target geometry. For Objaverse-Animatch, we use straight-line target distance divided by the target's bounding-box diagonal. All errors are multiplied by 100. These two metrics have different meanings, so their absolute values should not be compared across benchmark families.

\paragraph{Means, medians, and support.}
Unless stated otherwise, we collect the errors of all evaluated correspondences across the shape pairs in a dataset and compute their mean. Each evaluated correspondence contributes equally, so pairs with more evaluated correspondences contribute more to this mean. The camera study also reports the median of the same collection of errors.

An equal-pair mean averages the errors within each pair, then averages across pairs. Published baseline values retain their reported convention. Unspecified conventions are marked in \cref{tab:supp-surface-results}. We keep identity pairs, where a shape is matched to itself, when they are present in the original benchmark. Repeated annotation rows are also kept, with each row counted as a separate evaluation entry.

Direct support measures how many source points have a predicted match before filling. A supported point can still have an incorrect match. Dense-map results evaluate the completed map, including assignments copied from nearby matched source points during filling.

\paragraph{Experimental settings.}
Unless stated otherwise, the ablations described below use $608\times608$ pixels per view, $512\times512$ tracker inputs, and weighted medoid fusion followed by rejection and filling. The resolution comparison also includes $416\times416$ views. Spectral refinement is excluded unless a table explicitly includes it.

\Cref{tab:supp-pairs} lists the number of evaluated pairs and identity pairs for each dataset.

\begin{table}[H]
\centering
\caption{Directed pairs used by the full benchmark evaluations. Point-cloud evaluations use the same pair lists as their mesh counterparts.}
\label{tab:supp-pairs}
\scriptsize
\setlength{\tabcolsep}{3pt}
\begin{tabular*}{\columnwidth}{@{\extracolsep{\fill}}lcc@{}}
\toprule
Dataset & Pairs & Identity pairs \\
\midrule
FAUST$_r$ & 400 & 20 \\
SCAPE$_r$ & 400 & 20 \\
SHREC19$_r$ & 407 & 0 \\
SMAL$_r$ & 400 & 20 \\
TOPKIDS & 25 & 0 \\
DT4D$_r$ intra & 825 & 85 \\
DT4D$_r$ inter & 1200 & 0 \\
Objaverse-Animatch & 325 & 0 \\
\bottomrule
\end{tabular*}
\end{table}

\paragraph{Objaverse-Animatch construction.}
The benchmark contains 325 distinct animated assets, with one directed source-to-target pose pair per asset, giving 650 meshes. For each asset, we inspected the animation and manually chose two poses that appeared most different, interesting, or challenging to match. This was a visual judgment rather than an optimization of a numerical deformation score. Neither asset selection nor pose selection used correspondence results from \method{} or any evaluated baseline. The pose pairs therefore deliberately emphasize visible changes, rather than uniformly sampling animation time.

We export both selected poses in Blender world coordinates, preserving mesh-object order, vertex indices, and triangle connectivity. We verify finite coordinates, equal vertex counts, identical triangle-index arrays, stable object ranges, and index-preserving deformation modifiers. No remeshing, welding, or geometry cleanup is applied to the benchmark meshes. Vertex $i$ in the source therefore corresponds to vertex $i$ in the target, providing ground truth for every source vertex. All 325 pairs have different coordinates in their two poses. This benchmark evaluates pose changes within the same asset, including assets with multiple objects and disconnected geometry. Cross-instance matching and changes in connectivity between the inputs are separate settings.

\paragraph{Geometry and pose diversity.}
Meshes contain 557 to 226,580 vertices, with a median of 11,426. All 15 pairs exceeding 100,000 vertices are retained, and the benchmark contains 8,293,385 source vertices in total. There are 227 assets with multiple mesh objects. The unmodified triangle graphs have a median of 312 connected components, with 321 assets having more than one. These graph components include disconnected pieces created by unwelded seams and are not semantic-part counts.

To summarize pose variation independently of any matching method, we compute the root-mean-square displacement of corresponding vertices between the two poses in their shared world frame, divided by the target bounding-box diagonal. Across pairs, the median is 13.61\%, the interquartile range is 8.14\% to 21.05\%, and the range is 0.89\% to 401.52\%. This measures pose displacement, including global translation and rotation as well as articulation, rather than non-rigid deformation alone. The saved per-pair metadata records the source identifier and file hash, animation clip, selected preview-frame indices and original Blender times, object ranges, topology checks, and available author and license information, allowing the exact exported pair to be identified.

\paragraph{Published baselines and averaging.}
\Cref{tab:supp-surface-results} distinguishes our evaluations from published baseline results. UniMatch's released evaluator concatenates the correspondence errors from all pairs before taking their mean, confirming pooled averaging.\footnote{\href{https://github.com/larryshaw0079/UniMatch/blob/fb3b20ee132f436c69e654f21339b38c7d5ec597/micmatch/models/base.py\#L279}{UniMatch evaluator, lines 279 and 280.}} This does not establish the averaging used for baselines imported into its paper. We retain the dagger where that convention could not be verified, including SRIF, SNK, Synchronous Diffusion, and the imported classical baselines. The ZoomOut, Smooth Shells, and DiscreteOp values are reported in ULRSSM~\cite{cao2023robust}. The SHREC19 entries for ZoomOut and Smooth Shells are reported in SSLMSM~\cite{cao2023multimodal}. The classical ZoomOut row evaluates its baseline initialization, whereas our ZoomOut row refines the map predicted by \method{}. The averaging convention belongs to the evaluator, not to ZoomOut itself.

\paragraph{SGMatch checkpoint selection on Objaverse-Animatch.}
For \cref{tab:objaverse-animatch}, we evaluate three released SGMatch~\cite{ye2026sgmatch} checkpoints trained on TOPKIDS, SMAL, and DT4D, respectively. The DT4D training configuration includes both intraclass and interclass pairs, and we use its interclass evaluation configuration. For each test pair, we retain the successful checkpoint prediction with the lowest ground-truth error, then pool the selected correspondence errors. A pair fails only if all three checkpoints fail. This oracle selection introduces a favorable bias for SGMatch because it uses test ground truth to choose the best model separately for each pair, rather than evaluating a single checkpoint chosen in advance.

\paragraph{Reproducing published results.}
We could not complete an end-to-end SRIF evaluation with the released implementation.\footnote{\href{https://github.com/rqhuang88/SRIF/tree/408752851a2975f15fba4b5113bd406cfa3860fb}{SRIF release inspected for reproduction.}} It lacks the code connecting image morphing to dynamic reconstruction and surface-point extraction, and does not provide a complete path from final refinement to correspondence evaluation. Although the paper specifies several training settings, reproducing its results would require implementing these missing stages. We therefore report its published SHREC19 score only. We also retain UniMatch's published results: its repository\footnote{\href{https://github.com/larryshaw0079/UniMatch/tree/fb3b20ee132f436c69e654f21339b38c7d5ec597}{UniMatch release inspected for reproduction.}} omits the five preprocessing scripts listed in the README and the trained matcher checkpoints referenced by its evaluation configurations. These limitations prevent independent reproduction from the checked releases. They do not invalidate the published results.

\subsection{Camera Placement}
\label{sec:supp-cameras}
We compare three arrangements with nine cameras each. The optimized arrangement selects views for each pair using the coverage rule in \cref{sec:supp-render}. The fixed ring uses elevation $30^\circ$ and azimuths $0^\circ,40^\circ,\ldots,320^\circ$. The fixed sphere uses nine Fibonacci directions across the full sphere, shared by every pair. It does not apply the optimized arrangement's $45^\circ$ elevation limit.

All arrangements use the same pairwise orientation, rendering settings, seed 0, weighted fusion, rejection, and filling. Each arrangement fits its own shared camera distance. This comparison therefore changes elevation coverage and may change distance as well as view placement. It is not a comparison with identical allowed directions and a fixed common radius.

\Cref{tab:supp-cameras} reports pooled means and medians on 3,164 pairs across nine input and dataset groups, including all 325 Objaverse-Animatch pairs. Every camera arrangement completes all 325 Objaverse-Animatch pairs. The optimized arrangement has the lowest mean in eight groups and the lowest mean and median on Objaverse-Animatch. The fixed sphere has the lowest mean on SMAL. Median rankings differ slightly, with the fixed sphere also giving the lowest median on SCAPE meshes. The fixed ring has higher mean error than the optimized arrangement in every group. This experiment uses one generation seed and does not measure variation across seeds.

\begin{table*}[!t]
\centering
\caption{Camera placement with seed 0 and no spectral refinement. Each arrangement has nine views. Mean and median use pooled correspondence errors multiplied by 100. Objaverse-Animatch uses normalized Euclidean error, and the other rows use normalized geodesic error. Bold marks the lowest mean and median for each dataset.}
\label{tab:supp-cameras}
\scriptsize
\setlength{\tabcolsep}{3pt}
\begin{tabular*}{\textwidth}{@{\extracolsep{\fill}}lcccccc@{}}
\toprule
Dataset & Opt. mean & Opt. median & Ring mean & Ring median & Sphere mean & Sphere median \\
\midrule
FAUST$_r$ mesh & \textbf{2.157} & \textbf{1.633} & 2.184 & 1.645 & 2.167 & 1.641 \\
SCAPE$_r$ mesh & \textbf{2.655} & 1.962 & 2.949 & 2.055 & 2.686 & \textbf{1.957} \\
SHREC19$_r$ mesh & \textbf{4.269} & \textbf{2.572} & 4.355 & 2.688 & 4.308 & 2.585 \\
SMAL$_r$ mesh & 2.764 & 1.544 & 3.828 & 2.223 & \textbf{2.730} & \textbf{1.531} \\
TOPKIDS mesh & \textbf{2.219} & \textbf{0.824} & 3.339 & 1.011 & 2.448 & 0.846 \\
FAUST$_r$ points & \textbf{2.889} & \textbf{1.960} & 3.732 & 1.978 & 2.962 & 1.992 \\
SCAPE$_r$ points & \textbf{4.557} & \textbf{2.295} & 5.444 & 2.439 & 4.766 & 2.312 \\
SHREC19$_r$ points & \textbf{6.914} & \textbf{3.244} & 7.853 & 3.407 & 7.076 & 3.290 \\
Objaverse-Animatch & \textbf{3.334} & \textbf{0.841} & 3.837 & 1.042 & 3.693 & 0.885 \\
\bottomrule
\end{tabular*}
\end{table*}

\subsection{Rendering Resolution}
\Cref{tab:supp-resolution-results,tab:supp-resolution-points} compare $416\times416$ and $608\times608$ pixels per view on the full mesh and point-cloud benchmarks. Both resolutions use weighted medoid fusion and six generation seeds. The tables report pooled mean errors, with results shown separately without spectral refinement, with Spec.-ICP, and with ZoomOut.

\begin{table}[t]
\centering
\caption{Rendering resolution on mesh benchmarks with weighted fusion and six seeds. Entries are pooled mean geodesic errors multiplied by 100. Dataset abbreviations follow \cref{tab:surface-results}. Bold marks the lowest error in each column.}
\label{tab:supp-resolution-results}
\scriptsize
\setlength{\tabcolsep}{2pt}
\begin{tabular}{llccccccc}
\toprule
View & Refinement & F & S & H & M & T & Di & Dx\\
\midrule
416 px & None & 2.21 & 3.03 & 4.33 & 2.71 & 2.33 & 1.96 & 4.18\\
608 px & None & 2.05 & 2.52 & 4.17 & \textbf{2.40} & 2.05 & 1.80 & \textbf{4.00}\\
416 px & Spec.-ICP & 1.75 & 2.67 & 4.27 & 3.19 & 2.08 & 1.13 & 4.27\\
608 px & Spec.-ICP & \textbf{1.56} & \textbf{2.16} & 4.15 & 2.96 & \textbf{1.81} & 1.02 & 4.06\\
416 px & ZoomOut & 1.66 & 2.77 & 4.15 & 5.78 & 2.82 & 0.94 & 4.91\\
608 px & ZoomOut & 1.60 & 2.29 & \textbf{4.03} & 5.69 & 2.73 & \textbf{0.90} & 4.89\\
\bottomrule
\end{tabular}
\end{table}

\begin{table}[t]
\centering
\caption{Rendering resolution on point-cloud benchmarks with weighted fusion and six seeds. Entries are pooled mean geodesic errors multiplied by 100. F, S, and H denote FAUST$_r$, SCAPE$_r$, and SHREC19$_r$. Bold marks the lowest error in each column.}
\label{tab:supp-resolution-points}
\scriptsize
\setlength{\tabcolsep}{2pt}
\begin{tabular}{llccc}
\toprule
View & Refinement & F & S & H\\
\midrule
416 px & None & 2.85 & 5.05 & 6.86\\
608 px & None & 2.60 & 4.15 & 6.43\\
416 px & Spec.-ICP & 2.37 & 4.46 & 6.45\\
608 px & Spec.-ICP & 2.14 & 3.59 & 6.06\\
416 px & ZoomOut & 2.09 & 4.35 & 6.22\\
608 px & ZoomOut & \textbf{2.02} & \textbf{3.54} & \textbf{5.84}\\
\bottomrule
\end{tabular}
\end{table}

\subsection{Number of Generation Seeds}
\label{sec:supp-seeds}
We reuse the saved observations from the six generated videos per pair. For each seed count, we evaluate every subset of that size. There are 6, 15, 20, 15, 6, and 1 subsets for one through six seeds, respectively. For each subset, we recompute weighted fusion, rejection, filling, and evaluation. Reprojection agreement uses only observations from that subset. We do not average independently computed per-seed errors to obtain an ensemble map.

\begin{table*}[t]
\centering
\caption{Effect of the number of generation seeds on dense maps without spectral refinement. Entries average the pooled error across all seed subsets of the given size. Objaverse-Animatch uses normalized Euclidean error. Other rows use normalized geodesic error. Both are multiplied by 100. Bold marks the lowest error for each dataset.}
\label{tab:supp-seeds}
\scriptsize
\setlength{\tabcolsep}{3pt}
\begin{tabular*}{\textwidth}{@{\extracolsep{\fill}}lcccccc@{}}
\toprule
Dataset & 1 seed & 2 seeds & 3 seeds & 4 seeds & 5 seeds & 6 seeds \\
\midrule
FAUST$_r$ mesh & 2.1724 & 2.0999 & 2.0745 & 2.0596 & 2.0532 & \textbf{2.0492} \\
SCAPE$_r$ mesh & 2.7140 & 2.6072 & 2.5688 & 2.5473 & 2.5350 & \textbf{2.5234} \\
SHREC19$_r$ mesh & 4.3332 & 4.2347 & 4.2064 & 4.1888 & 4.1799 & \textbf{4.1710} \\
SMAL$_r$ mesh & 2.7065 & 2.5239 & 2.4643 & 2.4318 & 2.4131 & \textbf{2.3962} \\
TOPKIDS mesh & 2.1952 & 2.1149 & 2.0827 & 2.0645 & 2.0574 & \textbf{2.0466} \\
DT4D$_r$ intra & 1.9227 & 1.8519 & 1.8291 & 1.8177 & 1.8123 & \textbf{1.8045} \\
DT4D$_r$ inter & 4.2690 & 4.1113 & 4.0539 & 4.0252 & 4.0047 & \textbf{3.9957} \\
Objaverse-Animatch & 3.2997 & 3.1906 & 3.1573 & 3.1351 & 3.1309 & \textbf{3.1224} \\
FAUST$_r$ points & 2.8424 & 2.6968 & 2.6500 & 2.6258 & 2.6111 & \textbf{2.6037} \\
SCAPE$_r$ points & 4.5583 & 4.3282 & 4.2400 & 4.1946 & 4.1662 & \textbf{4.1452} \\
SHREC19$_r$ points & 6.9307 & 6.6487 & 6.5548 & 6.5039 & 6.4640 & \textbf{6.4345} \\
\bottomrule
\end{tabular*}
\end{table*}

Algorithm~\ref{alg:supp-seed-subsets} makes the averaging order explicit. Each seed subset first produces a new correspondence map, which is then scored.

\begin{algorithm}[H]
\caption{Evaluating the number of generation seeds.}
\label{alg:supp-seed-subsets}
\footnotesize
\begin{algorithmic}[1]
\Require Saved observations for six seeds on all pairs in one dataset
\Ensure Mean error $E_k$ for each seed count $k$
\For{$k=1,\ldots,6$}
    \ForAll{subsets $S\subseteq\{0,1,2,3,4,5\}$ with $|S|=k$}
        \ForAll{shape pairs}
            \State Keep only observations from seeds in $S$
            \State Recompute weights, fusion, rejection, and filling using Algorithm~\ref{alg:supp-match}
            \State Score the resulting dense map
        \EndFor
        \State Compute $E(S)$ by pooling correspondence errors across the dataset
    \EndFor
    \State Set $E_k$ to the mean of $E(S)$ over all subsets of size $k$
\EndFor
\State \Return $E_1,\ldots,E_6$
\end{algorithmic}
\end{algorithm}

\Cref{tab:supp-seeds} averages the dataset's pooled error over all subsets of each size. The analysis covers 5,189 pairs across eleven groups. The six-seed results reproduce the main-paper scores. Mean error decreases at every step in all eleven groups. Using six seeds instead of one reduces error by 3.74\% to 11.47\%. Three seeds capture about 76\% to 81\% of that improvement. These are averages over subsets of the six available seeds, not confidence intervals or a guarantee that every individual added seed helps.

\begin{table*}[!t]
    \centering
    \caption{Expanded surface comparison. Regimes are zero-shot (ZS), pair-fitted (PF), correspondence-trained (CT), and classical (C). Our entries use pooled means. Across our 10 six-seed benchmark/input settings (seven surface and three point-cloud), each evaluated without refinement, with Spec.-ICP, and with ZoomOut, equal-pair averaging changes error by only 0.34\% on average (absolute relative difference). Excluding TOPKIDS, the difference is 0.008\%. We remain state of the art on TOPKIDS with equal-pair error 1.87 using Spec.-ICP, versus GAMMA's 2.30. Other notation follows \cref{tab:surface-results}. $^{*}$Equal-pair mean. $^{\dagger}$Published result whose pooled versus equal-pair averaging could not be verified. $^{\ddagger}$Pooled mean with a different SMAL split. Bold marks the lowest reported error in each column, including ties.}
    \label{tab:supp-surface-results}
    \scriptsize
    \setlength{\tabcolsep}{2pt}
    \begin{tabular*}{\textwidth}{@{\extracolsep{\fill}}lllccccccc@{}}
        \toprule
        Method & Regime & Refinement & F & S & H & M & T & Di & Dx \\
        \midrule
        \multicolumn{10}{@{}l}{\emph{Methods based on pretrained visual models}} \\
        Diff3F (UniMatch)$^{\dagger}$~\cite{dutt2024diff3f,xiao2026unimatch} & ZS & None & 20.70 & 22.10 & 26.30 & 28.40 & 31.00 & - & - \\
        Diff3F (our evaluation) & ZS & None & 13.01 & 14.76 & 17.23 & 27.82 & 17.72 & 14.94 & 28.52 \\
        Diff3F (our evaluation) & ZS & Spec.-ICP (S) & 9.03 & 10.60 & 12.03 & 24.02 & 15.00 & 11.42 & 25.85 \\
        Diff3F (our evaluation) & ZS & ZoomOut (S) & 6.66 & 8.29 & 9.62 & 22.93 & 12.04 & 9.55 & 22.89 \\
        SRIF$^{\dagger}$~\cite{sun2024srif} & PF & Non-rigid registration & - & - & 8.23 & - & - & - & - \\
        GAMMA$^{*}$~\cite{liu2026gamma} & PF & None & 1.50 & 1.80 & \textbf{3.00} & \textbf{2.40} & 2.90 & - & - \\
        GAMMA$^{*}$ & PF & Spec.-ICP (S) & \textbf{1.30} & \textbf{1.70} & 3.10 & 3.70 & 2.30 & - & - \\
        GAMMA$^{*}$ & PF & ZoomOut (S) & 1.50 & 1.90 & 3.20 & 6.00 & 3.30 & - & - \\
        \method{} (1 seed) & ZS & None & 2.17 & 2.71 & 4.33 & 2.71 & 2.20 & 1.92 & 4.27 \\
        \method{} (6 seeds) & ZS & None & 2.05 & 2.52 & 4.17 & \textbf{2.40} & 2.05 & 1.80 & 4.00 \\
        \method{} (6 seeds) & ZS & Spec.-ICP (S) & 1.56 & 2.16 & 4.15 & 2.96 & \textbf{1.81} & 1.02 & 4.06 \\
        \method{} (6 seeds) & ZS & ZoomOut (S) & 1.60 & 2.29 & 4.03 & 5.69 & 2.73 & \textbf{0.90} & 4.89 \\
        \midrule
        \multicolumn{10}{@{}l}{\emph{Deep functional-map methods}} \\
        ULRSSM~\cite{cao2023robust} & CT & Test-time adaptation (L) & 1.60 & 1.90 & 4.60 & 3.90 & 9.20 & \textbf{0.90} & 4.10 \\
        Hybrid ULRSSM~\cite{bastian2024hybrid} & CT & Test-time adaptation (L) & 1.50 & 1.80 & 3.60 & 3.30 & 5.00 & 1.00 & 3.50 \\
        Sync. Diffusion$^{\dagger}$~\cite{cao2024synchronous} & CT & None & 1.50 & 1.80 & 3.40 & 3.60 & 5.40 & \textbf{0.90} & 3.90 \\
        SGMatch~\cite{ye2026sgmatch} & CT & Test-time adaptation (L) & 1.40 & 1.80 & 3.30 & 2.50 & 2.90 & 1.00 & \textbf{3.40} \\
        UniMatch~\cite{xiao2026unimatch} & CT & None & 1.60 & 1.90 & 3.20 & 4.80 & 5.90 & - & - \\
        DiffuMatch$^{*}$~\cite{pierson2025diffumatch} & CT & ZoomOut (S) & 1.90 & 4.40 & 3.90 & 10.10 & - & 1.80 & 8.60 \\
        DeepFAFM~\cite{luo2024dfafm} & CT & Filter recovery (S) & 1.60 & 1.90 & - & 4.30 & 6.30 & \textbf{0.90} & 4.20 \\
        Advanced FMaps$^{\ddagger}$~\cite{luo2026advanced} & CT & Task-dependent (S) & 1.80 & 2.30 & 5.90 & 2.60 & 5.90 & - & 3.50 \\
        \midrule
        \multicolumn{10}{@{}l}{\emph{Classical or optimization-based functional maps}} \\
        ZoomOut$^{\dagger}$~\cite{melzi2019zoomout} & C & ZoomOut (S) & 6.10 & 7.50 & 7.80 & 38.40 & 33.70 & 4.00 & 29.00 \\
        Smooth Shells$^{\dagger}$~\cite{eisenberger2020smoothshells} & C & None & 2.50 & 4.70 & 7.60 & 36.10 & 11.80 & 1.10 & 6.30 \\
        SNK$^{\dagger}$~\cite{attaiki2023snk} & PF & ZoomOut (S) & 1.80 & 4.70 & 5.80 & 9.10 & - & - & - \\
        DiscreteOp$^{\dagger}$~\cite{ren2021discrete} & C & None & 5.60 & 13.10 & - & 38.10 & 35.50 & 3.60 & 27.60 \\
        \bottomrule
    \end{tabular*}
    \par\smallskip
    {\footnotesize\raggedright
    \textbf{Diff3F.} Spec.-ICP and ZoomOut independently refine the cosine maps using the same settings as our method. Without refinement, \method{} achieves 4.1 to 11.6 times lower pooled error than Diff3F.\par
    \textbf{SRIF.} The reported error of 8.23 on 407 SHREC19 pairs comes from Table~5 and Appendix~A.6 of~\cite{sun2024srif}, not our evaluation.\par
    \textbf{Advanced FMaps.} The SHREC19 result uses SCAPE training. With FAUST training, the error is 6.20.\par
    \textbf{SNK.} Evaluation uses 430 SHREC19 pairs rather than our 407, and a SMAL split of 25/25 shapes rather than our 29/20.\par}

\end{table*}

\subsection{Tracking Budget}
This earlier ablation uses all 25 pairs from the official high-resolution TOPKIDS meshes and their supplied annotations, with $416\times416$ views in a $1248\times1248$ montage, $512\times512$ tracking, six seeds, and unweighted medoid fusion followed by rejection and filling. We vary the number of source points selected for tracking while reusing the same videos for every budget. We sample source vertices according to their associated surface area. Each larger budget includes all vertices selected for the smaller budgets, and ``All'' includes every source vertex.

\begin{table}[H]
\centering
\caption{Tracking budget on high-resolution TOPKIDS meshes, using the earlier 416-pixel-view, unweighted-fusion configuration. Error is mean geodesic error multiplied by 100, averaged equally across pairs. Direct support is the percentage of source points matched before filling. Bold marks the best values.}
\label{tab:supp-tracking-budget}
\scriptsize
\setlength{\tabcolsep}{2pt}
\begin{tabular*}{\columnwidth}{@{\extracolsep{\fill}}lccccc@{}}
\toprule
Tracked points & 5k & 10k & 20k & 40k & All \\
\midrule
Error & 4.73 & 3.91 & 3.35 & 3.18 & \textbf{3.13} \\
Direct support (\%) & 7.46 & 14.68 & 28.07 & 46.91 & \textbf{51.61} \\
\bottomrule
\end{tabular*}
\end{table}

\begin{table}[H]
\centering
\caption{Mean computation time in seconds for one seed per pair. The subtotal excludes stages whose computation and file access were not timed separately. The first row includes orientation search, source and target rendering, and target projection and visibility. These steps are computed once per pair and reused across seeds.}
\label{tab:supp-time}
\scriptsize
\setlength{\tabcolsep}{3pt}
\begin{tabular*}{\columnwidth}{@{\extracolsep{\fill}}lcc@{}}
\toprule
Stage & Standard & Objaverse \\
\midrule
Orientation, rendering, and visibility & 23.60 & 120.85 \\
Video generation & 383.50 & 382.62 \\
Tracking and native readout & 40.03 & 67.91 \\
Weighted medoid, rejection, and filling & 0.34 & 1.07 \\
Computation subtotal & 447.47 & 572.46 \\
\bottomrule
\end{tabular*}
\end{table}

\begin{table*}[!t]
\centering
\caption{Removing video generation on all 5,189 pairs. Entries are pooled mean errors multiplied by 100 after weighted fusion, rejection, and filling, without spectral refinement. Objaverse-Animatch uses normalized Euclidean error, and all other rows use normalized geodesic error. The generated-video baseline uses seed 0. Lower is better, and bold marks the lowest error in each row.}
\label{tab:supp-no-video}
\scriptsize
\setlength{\tabcolsep}{3pt}
\begin{tabular*}{\textwidth}{@{\extracolsep{\fill}}lrcccc@{}}
\toprule
Dataset/input & Pairs & RoMa v2 & Cross-fade + tracker & Endpoint-only tracker & Generated video \\
\midrule
FAUST$_r$ mesh & 400 & 11.83 & 19.56 & 9.89 & \textbf{2.16} \\
SCAPE$_r$ mesh & 400 & 12.99 & 19.18 & 15.55 & \textbf{2.66} \\
SHREC19$_r$ mesh & 407 & 14.31 & 23.46 & 15.06 & \textbf{4.27} \\
SMAL$_r$ mesh & 400 & 13.31 & 26.40 & 14.84 & \textbf{2.76} \\
TOPKIDS mesh & 25 & 15.48 & 21.07 & 17.59 & \textbf{2.22} \\
DT4D$_r$ intra & 825 & 7.77 & 16.89 & 7.23 & \textbf{1.90} \\
DT4D$_r$ inter & 1200 & 20.14 & 28.22 & 18.81 & \textbf{4.24} \\
Objaverse-Animatch & 325 & 5.06 & 9.13 & 6.40 & \textbf{3.33} \\
FAUST$_r$ points & 400 & 12.95 & 19.29 & 12.24 & \textbf{2.89} \\
SCAPE$_r$ points & 400 & 17.32 & 20.10 & 16.86 & \textbf{4.56} \\
SHREC19$_r$ points & 407 & 18.45 & 24.85 & 17.68 & \textbf{6.91} \\
\bottomrule
\end{tabular*}
\end{table*}

\Cref{tab:supp-tracking-budget} shows that tracking more points reduces error and increases direct support, the percentage of source points with a match before filling. Error decreases from 4.73 at 5,000 points to 3.18 at 40,000 points, with only a small further decrease to 3.13 when using all points. We fill the remaining unmatched points to produce a complete map for every budget. The 3.13 result is therefore not a repeat of the main-table TOPKIDS experiment, which uses lower-resolution benchmark meshes and annotations, 608-pixel views, and weighted fusion. That configuration gives 2.05 pooled and 2.10 equal-pair error without refinement. The difference cannot be attributed to averaging or tracking budget alone.

\subsection{Computation Time}
\label{sec:supp-time}
We estimate the average computation time for matching one shape pair with one generation seed. Generation and tracking timings were recorded on NVIDIA H200 GPUs. We separately time the final weighted medoid, rejection, and filling on one AMD EPYC 9555 CPU thread, using saved tracks from seed 1 for every pair with inputs already in memory. The standard group includes the five mesh and three point-cloud benchmarks from the camera study, excluding DT4D. Video generation dominates the time in \cref{tab:supp-time}.

We exclude model loading, file reading, and result writing when timed separately. Transfers between CPU and GPU, including moving models out of GPU memory, remain included. Text prompts were encoded once per batch and reused across its videos. We divide the total encoding time by the number of videos and include this per-video cost in generation.

Camera selection and parts of input preparation were timed together with file operations. We exclude these timers because their computation cannot be separated from file access. They average 8.16 seconds per standard pair and 13.00 seconds per Objaverse-Animatch pair. The table therefore reports a computation subtotal, not the full pipeline runtime.

\makeatletter
\setlength{\@dblfptop}{0pt}
\setlength{\@dblfpsep}{12pt}
\makeatother

\subsection{Role of Video Generation}
\label{sec:supp-no-video}

We test whether generated motion improves correspondence over directly matching or tracking the rendered endpoints. We evaluate three controls on all 5,189 pairs across the eleven benchmark/input settings in \cref{tab:supp-no-video}. All controls use the saved pairwise orientations and nine cameras, with source and target images reconstructed using the paper renderer at $608\times608$ pixels per view. The gray appearance and sphere-per-point rendering are unchanged. We use the same source query pixels, target point-index readout, weighted fusion, rejection, and filling, and evaluate every method before spectral refinement.

\paragraph{Controls.}
\emph{Direct image matching} uses frozen RoMa v2 with the official v2.0.1 weights and the \texttt{precise} setting.\footnote{\href{https://github.com/Parskatt/RoMaV2}{RoMa v2 official implementation and pretrained weights.}} We sample its dense forward warp at the source query pixels without random match sampling or RANSAC. Its predicted overlap probability supplies the confidence weight, whereas the tracking methods use predicted visibility.

\noindent\emph{Cross-fade + tracker} replaces generated motion with 53 frames that linearly blend the source image into the target, preserving both endpoints exactly. \emph{Endpoint-only tracking} gives the tracker only the source and target images as a two-frame sequence. Both tracking controls use the same frozen TAPNext++~\cite{jung2026tapnextpp}, $512\times512$ tracker resolution, and groups of 1024 queries as our method. Each control is evaluated once per pair, and the generated-video baseline uses seed 0.

\paragraph{Results.}
Generated videos give the lowest error in every setting. On Objaverse-Animatch, error falls from 5.06 with direct image matching, 9.13 with cross-fading, and 6.40 with endpoint-only tracking to 3.33 with generated video. On TOPKIDS, the corresponding errors are 15.48, 21.07, and 17.59 versus 2.22. Cross-fading is worse than endpoint-only tracking in all eleven settings, so adding intermediate frames alone does not explain the improvement. These results support the value of the motion produced by the video model beyond the rendered endpoints and the tracker's own prior.

\begin{table*}[!t]
\centering
\caption{2D endpoint diagnostics on the same 5,189 pairs as \cref{tab:supp-no-video}, using generated seed 0. Each query is a ground-truth annotation in one camera view with a visible target. The upper panel counts an endpoint as correct when it lands on target foreground within 30.4 pixels of the ground-truth projection. All eligible queries remain in the denominator. The lower panel measures pixel error on the shared subset where all four methods land on foreground. Results are pooled across queries and views. Bold marks the best value in each row.}
\label{tab:supp-endpoint-2d}
\scriptsize
\setlength{\tabcolsep}{3pt}
\begin{tabular*}{\textwidth}{@{\extracolsep{\fill}}lrcccc@{}}
\toprule
Dataset/input & Queries & RoMa v2 & Cross-fade + tracker & Endpoint-only tracker & Generated video \\
\midrule
\multicolumn{6}{c}{Foreground-aware endpoint accuracy (\%, higher is better)} \\
\midrule
FAUST$_r$ mesh & 6,237,482 & 81.08 & 40.99 & 75.69 & \textbf{98.10} \\
SCAPE$_r$ mesh & 6,030,409 & 69.98 & 31.42 & 57.23 & \textbf{97.88} \\
SHREC19$_r$ mesh & 5,831,596 & 73.54 & 32.56 & 67.03 & \textbf{96.93} \\
SMAL$_r$ mesh & 4,648,342 & 67.37 & 20.69 & 59.81 & \textbf{95.26} \\
TOPKIDS mesh & 618,819 & 70.07 & 32.32 & 57.35 & \textbf{98.06} \\
DT4D$_r$ intra & 17,455,333 & 87.27 & 52.73 & 84.94 & \textbf{98.39} \\
DT4D$_r$ inter & 23,454,250 & 61.39 & 21.98 & 48.54 & \textbf{94.58} \\
Objaverse-Animatch & 7,726,280 & 80.98 & 42.60 & 70.38 & \textbf{89.36} \\
FAUST$_r$ points & 5,279,182 & 80.85 & 43.49 & 75.07 & \textbf{97.44} \\
SCAPE$_r$ points & 5,013,752 & 61.15 & 32.96 & 56.00 & \textbf{94.51} \\
SHREC19$_r$ points & 4,293,055 & 69.65 & 33.54 & 66.97 & \textbf{93.52} \\
\midrule
\multicolumn{6}{c}{Mean pixel error on shared foreground queries (lower is better)} \\
\midrule
FAUST$_r$ mesh & 3,672,303 & 11.08 & 27.81 & 16.20 & \textbf{5.43} \\
SCAPE$_r$ mesh & 3,260,378 & 23.15 & 35.55 & 34.06 & \textbf{7.43} \\
SHREC19$_r$ mesh & 2,846,183 & 19.67 & 32.11 & 26.67 & \textbf{9.56} \\
SMAL$_r$ mesh & 1,943,832 & 22.94 & 41.02 & 30.37 & \textbf{8.16} \\
TOPKIDS mesh & 369,370 & 26.20 & 40.28 & 37.68 & \textbf{4.60} \\
DT4D$_r$ intra & 11,241,305 & 8.05 & 19.55 & 10.28 & \textbf{3.72} \\
DT4D$_r$ inter & 9,924,755 & 32.78 & 40.31 & 43.36 & \textbf{10.99} \\
Objaverse-Animatch & 4,756,226 & 14.68 & 30.38 & 22.63 & \textbf{10.43} \\
FAUST$_r$ points & 3,630,800 & 17.97 & 31.83 & 22.46 & \textbf{10.22} \\
SCAPE$_r$ points & 3,279,708 & 37.49 & 41.84 & 40.11 & \textbf{14.14} \\
SHREC19$_r$ points & 2,503,307 & 27.47 & 36.88 & 30.80 & \textbf{14.49} \\
\bottomrule
\end{tabular*}
\end{table*}

\paragraph{2D endpoint accuracy.}
To separate endpoint prediction from the final 3D correspondence pipeline, \cref{tab:supp-endpoint-2d} compares each predicted target pixel with the projection of its ground-truth target vertex. We use the same source queries for all methods and include only annotations whose target vertex is visible in that view. The threshold is 5\% of the 608-pixel view width, or 30.4 pixels. No confidence filtering, multiview fusion, outlier rejection, filling, or spectral refinement is applied.

The saved generated-video cache retains endpoint coordinates only for predictions landing on target foreground. We therefore require a foreground hit for every method in the upper panel, counting missing or background readouts as failures rather than removing them from the denominator.

\noindent Generated videos achieve the highest accuracy in every setting. This conclusion also holds if we allow background endpoints within the threshold to count as correct for the three controls while still counting every missing generated endpoint as incorrect.

The lower panel isolates localization error on the identical subset where all four methods have foreground endpoints. This subset covers 41.82\% to 68.78\% of eligible queries, depending on the setting, so its means are conditional and should be read together with the upper panel. Generated videos have the lowest mean pixel error in all eleven settings. These measurements support improved endpoint prediction before correspondence processing, but do not assess the accuracy of intermediate trajectories.

\begin{table*}[!t]
\centering
\caption{Rejection and filling on all 5,189 pairs using the main six-seed configuration, before spectral refinement. Source support is pooled over all source vertices. Errors are pooled over evaluated ground-truth correspondences and multiplied by 100, using normalized geodesic distance for classic benchmarks and target bounding-box-normalized Euclidean distance for Objaverse-Animatch. Before, kept, and removed refer to direct predictions before rejection, surviving predictions, and rejected predictions, respectively. Filled reports final errors on points assigned by filling. These subsets differ. The final two columns compare dense maps on identical full evaluation sets, with the better value in bold.}
\label{tab:supp-rejection-filling}
\scriptsize
\setlength{\tabcolsep}{2pt}
\begin{tabular*}{\textwidth}{@{\extracolsep{\fill}}lrrrrrrrr@{}}
\toprule
 & \multicolumn{2}{c}{Source support (\%)} & \multicolumn{4}{c}{Subset error} & \multicolumn{2}{c}{Dense error} \\
\cmidrule(lr){2-3}\cmidrule(lr){4-7}\cmidrule(lr){8-9}
Dataset/input & Before & After & Before & Kept & Removed & Filled & No rejection & Full \\
\midrule
FAUST$_r$ mesh & 96.85 & 85.51 & 2.20 & 1.65 & 7.58 & 5.54 & 2.28 & \textbf{2.05} \\
SCAPE$_r$ mesh & 99.32 & 87.35 & 2.71 & 2.22 & 7.38 & 5.36 & 2.72 & \textbf{2.52} \\
SHREC19$_r$ mesh & 95.08 & 81.47 & 4.31 & 3.70 & 8.92 & 7.45 & 4.35 & \textbf{4.17} \\
SMAL$_r$ mesh & 95.28 & 77.99 & 2.60 & 1.87 & 7.26 & 5.33 & 2.66 & \textbf{2.40} \\
TOPKIDS mesh & 96.88 & 86.83 & 1.98 & 1.14 & 9.29 & 8.04 & 2.20 & \textbf{2.05} \\
DT4D$_r$ intra & 93.24 & 84.45 & 1.94 & 1.19 & 9.66 & 5.70 & 2.40 & \textbf{1.80} \\
DT4D$_r$ inter & 96.30 & 78.78 & 4.37 & 3.24 & 10.31 & 7.52 & 4.52 & \textbf{4.00} \\
Objaverse-Animatch & 56.37 & 42.58 & 3.64 & 2.14 & 8.29 & 3.85 & 3.95 & \textbf{3.12} \\
FAUST$_r$ points & 82.09 & 74.02 & 3.11 & 2.03 & 15.24 & 5.72 & 3.45 & \textbf{2.60} \\
SCAPE$_r$ points & 85.29 & 75.02 & 4.81 & 3.53 & 17.38 & 7.95 & 5.00 & \textbf{4.15} \\
SHREC19$_r$ points & 77.76 & 69.40 & 6.93 & 5.10 & 21.64 & 11.14 & 7.40 & \textbf{6.43} \\
\bottomrule
\end{tabular*}
\end{table*}

\subsection{Rejection and Filling}
\label{sec:supp-rejection-filling}
We study two steps that turn the fused predictions into a complete correspondence map. \emph{Rejection} removes unreliable matches, using 64 neighboring source vertices and a threshold of 1.0. \emph{Filling} then assigns each unmatched source vertex the target match of its nearest source vertex that still has a prediction. Filling therefore handles both missing predictions and matches removed by rejection.

We use the main six-seed predictions, with 608-pixel views and a 512-pixel tracker. To measure the effect of rejection, we compare two versions: one that fills missing predictions without rejecting any matches, and one that applies rejection before filling. Both are evaluated on the same full set of ground-truth correspondences.

In \cref{tab:supp-rejection-filling}, \emph{source support} is the percentage of source vertices with a prediction before filling. The subset-error columns show errors before rejection, on kept and removed matches, and on matches assigned by filling. Because these columns contain different groups of points, their errors are not directly comparable. The final two columns provide the comparison on the same evaluation set: rejection lowers the final error in all eleven settings.

For example, on TOPKIDS, rejection reduces source support from 96.88\% to 86.83\%, but improves the final error from 2.20 to 2.05 after filling. This uses the current six-seed configuration, rather than the earlier setup in \cref{tab:supp-tracking-budget}. On Objaverse-Animatch, filling supplies 57.42\% of the final matches. A complete map therefore does not mean that every source vertex was successfully tracked.

\subsection{Simple Objaverse-Animatch Baselines}
\label{sec:supp-simple-objaverse}
To test how much the shared world coordinates alone explain the results, we evaluate two geometry-only baselines on all 325 original pose pairs. Nearest-neighbor matching assigns every source vertex to the closest target vertex in the original shared frame. Rigid ICP alternates Euclidean nearest-neighbor assignments and a least-squares rigid fit, allowing rotation and translation but no scaling or reflection. We run it from the original alignment and from centroid translation, retaining the solution with the lower nearest-neighbor fitting residual. This selection uses no ground truth.

We use all vertices without subsampling and stop after at most 100 iterations, or when the change in RMS fitting residual is at most $10^{-7}$ times the target bounding-box diagonal. 
We then assign each transformed source vertex to its nearest target vertex. Both baselines ignore vertex-index correspondences, connectivity, appearance, and learned features. Errors use exactly the native target geometry and pooled evaluation of the main Objaverse-Animatch comparison.

The selected ICP run meets the convergence tolerance for 311 pairs, while the remaining 14 reach the iteration limit.

\begin{table}[H]
\centering
\caption{Simple geometric baselines on all 325 Objaverse-Animatch pairs and 8,293,385 source vertices. Pooled normalized Euclidean error multiplied by 100, lower is better. \method{} uses six seeds without spectral refinement.}
\label{tab:supp-simple-objaverse}
\scriptsize
\setlength{\tabcolsep}{3pt}
\begin{tabular*}{\columnwidth}{@{\extracolsep{\fill}}lc@{}}
\toprule
Method & Error \\
\midrule
3D nearest neighbor & 9.59 \\
Rigid ICP + nearest neighbor & 8.03 \\
\method{} & \textbf{3.12} \\
\bottomrule
\end{tabular*}
\end{table}

\clearpage
\clearpage
\onecolumn
\setcounter{figure}{0}
\renewcommand{\thefigure}{S\arabic{figure}}
\makeatletter
\renewcommand{\theHfigure}{supp.\arabic{figure}}
\makeatother
\section{Additional Qualitative Results on Objaverse-Animatch}
\label{sec:supp-objaverse-qualitative}
\begin{figure}[H]
    \centering
    \includegraphics[width=0.94\linewidth,height=0.85\textheight,keepaspectratio]{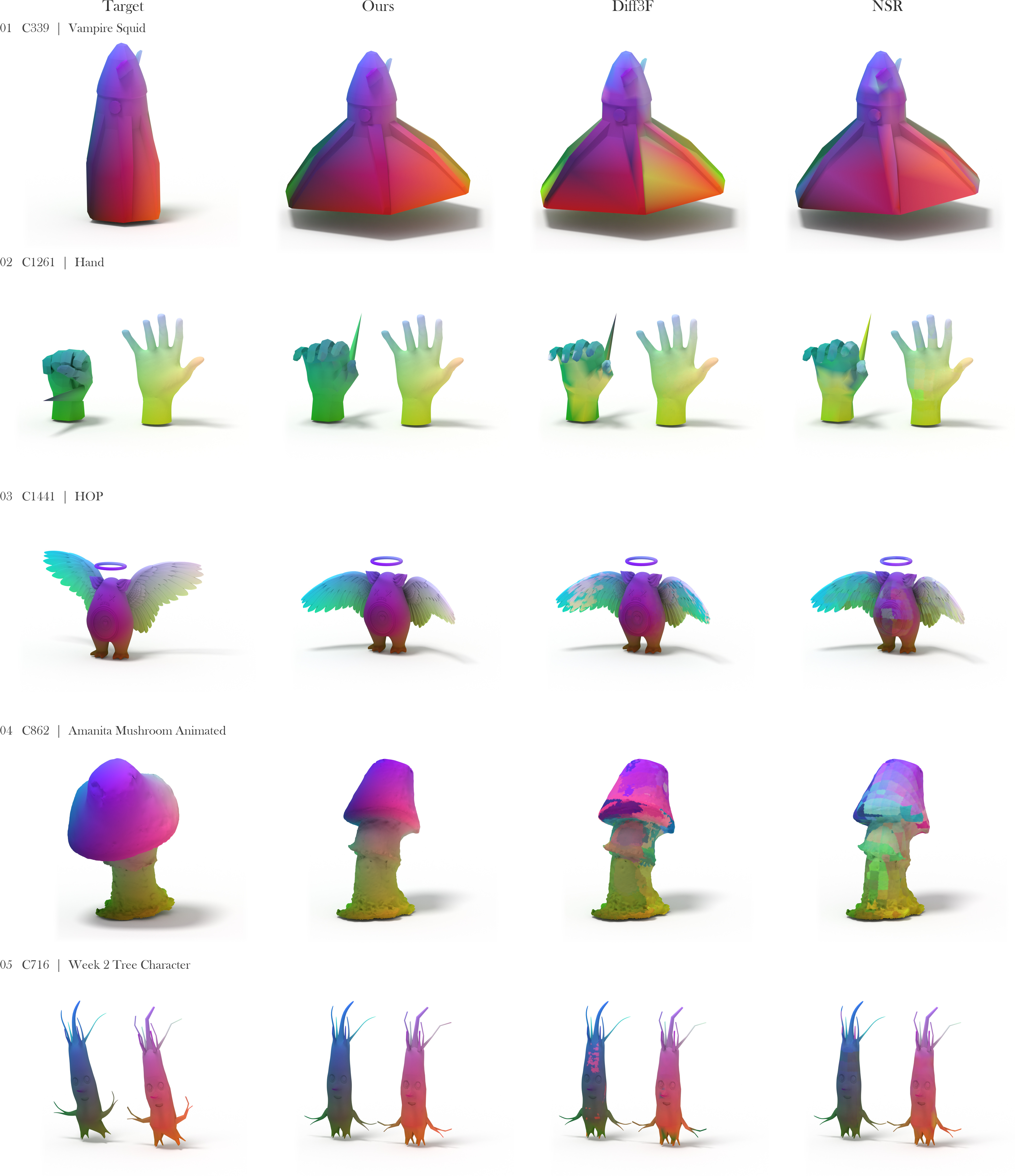}
    \caption{Additional Objaverse-Animatch comparisons. Target colors are transferred to the source by \method{} (Ours), Diff3F~\cite{dutt2024diff3f}, and NSR~\cite{du2025hnsr}.}
    \label{fig:supp-objaverse-best50-01}
\end{figure}
\clearpage
\begin{figure}[H]
    \centering
    \includegraphics[width=0.94\linewidth,height=0.85\textheight,keepaspectratio]{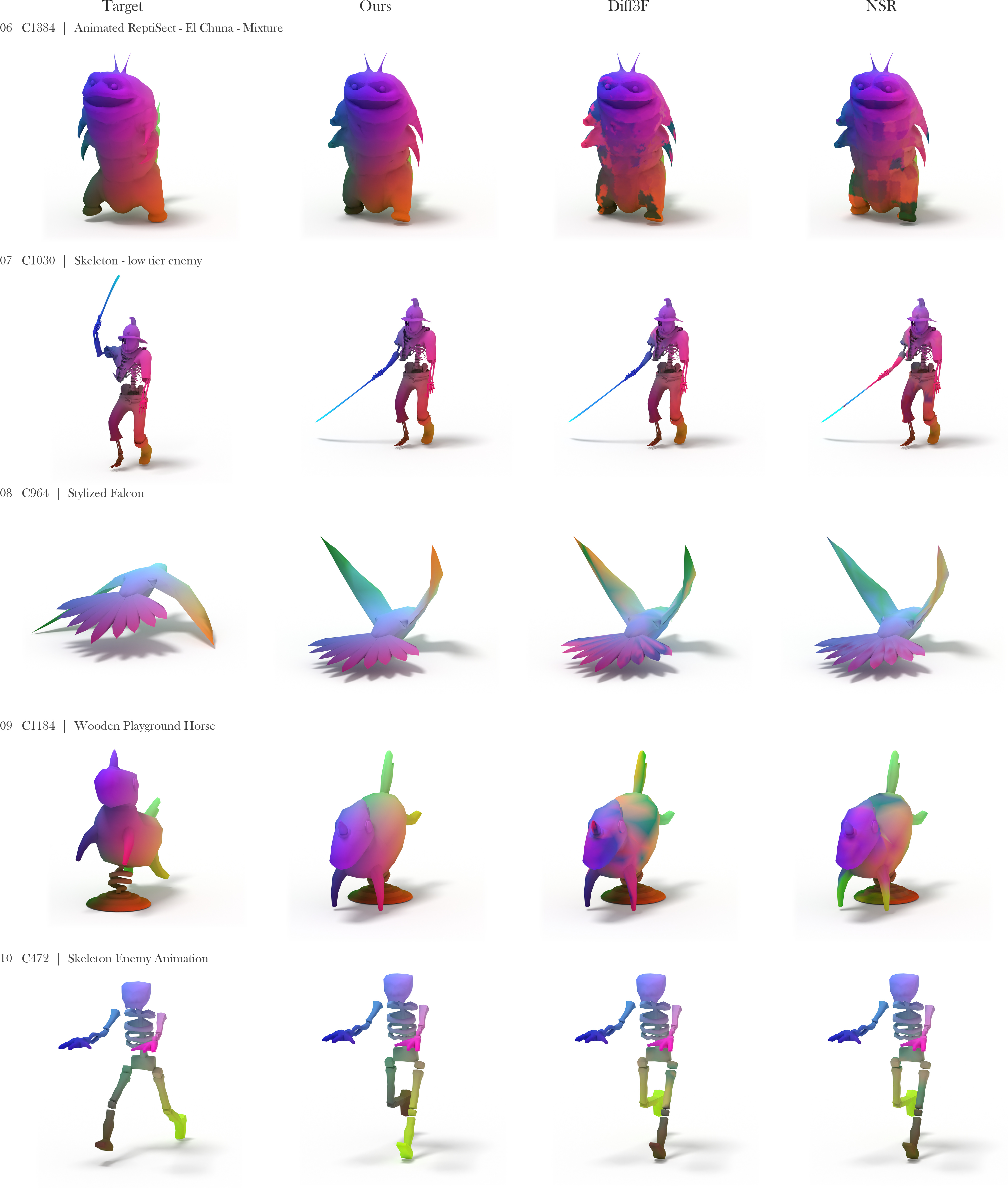}
    \caption{Additional Objaverse-Animatch comparisons. Target colors are transferred to the source by \method{} (Ours), Diff3F~\cite{dutt2024diff3f}, and NSR~\cite{du2025hnsr}.}
    \label{fig:supp-objaverse-best50-02}
\end{figure}
\clearpage
\begin{figure}[H]
    \centering
    \includegraphics[width=0.94\linewidth,height=0.85\textheight,keepaspectratio]{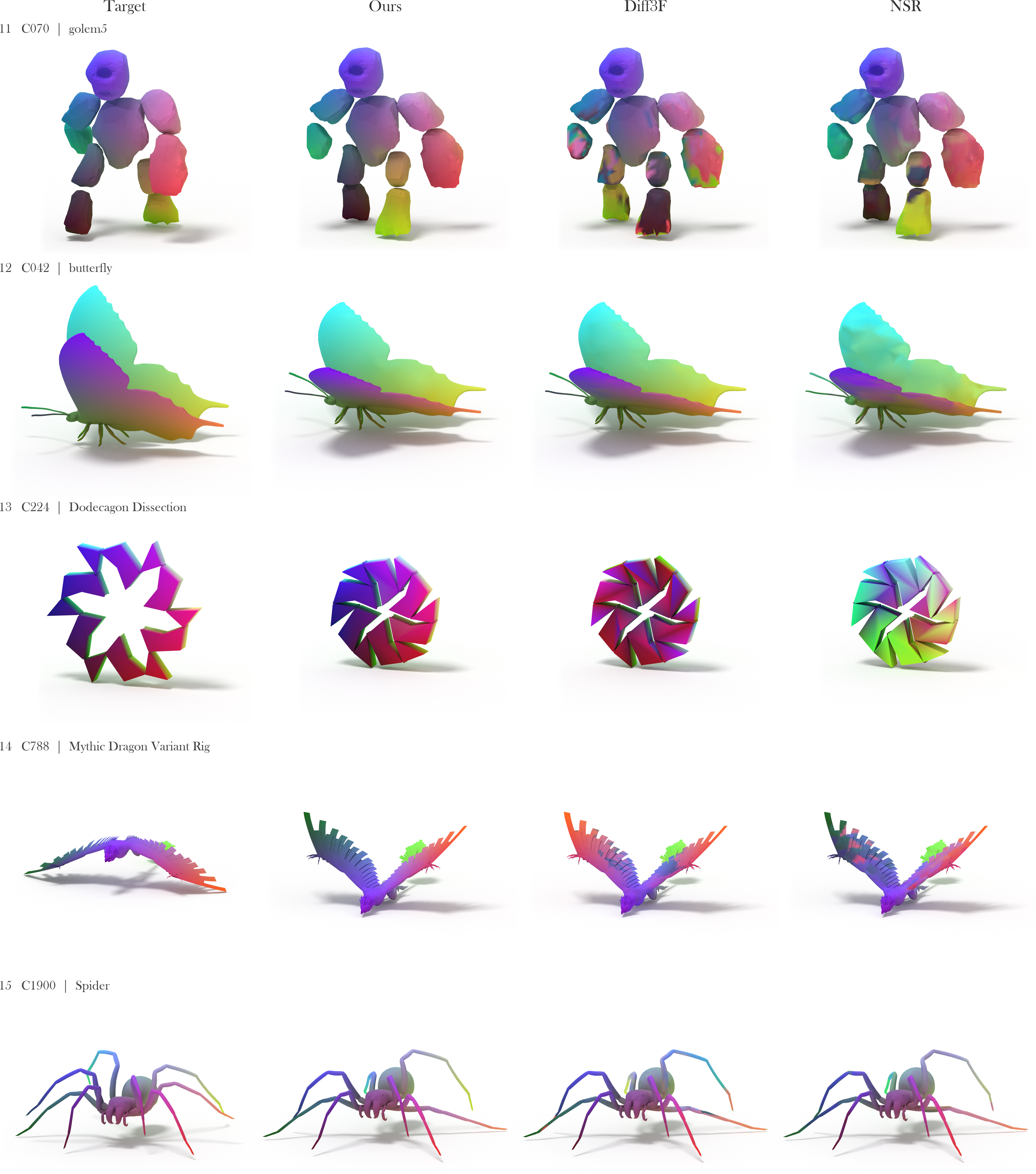}
    \caption{Additional Objaverse-Animatch comparisons. Target colors are transferred to the source by \method{} (Ours), Diff3F~\cite{dutt2024diff3f}, and NSR~\cite{du2025hnsr}.}
    \label{fig:supp-objaverse-best50-03}
\end{figure}
\clearpage
\begin{figure}[H]
    \centering
    \includegraphics[width=0.94\linewidth,height=0.85\textheight,keepaspectratio]{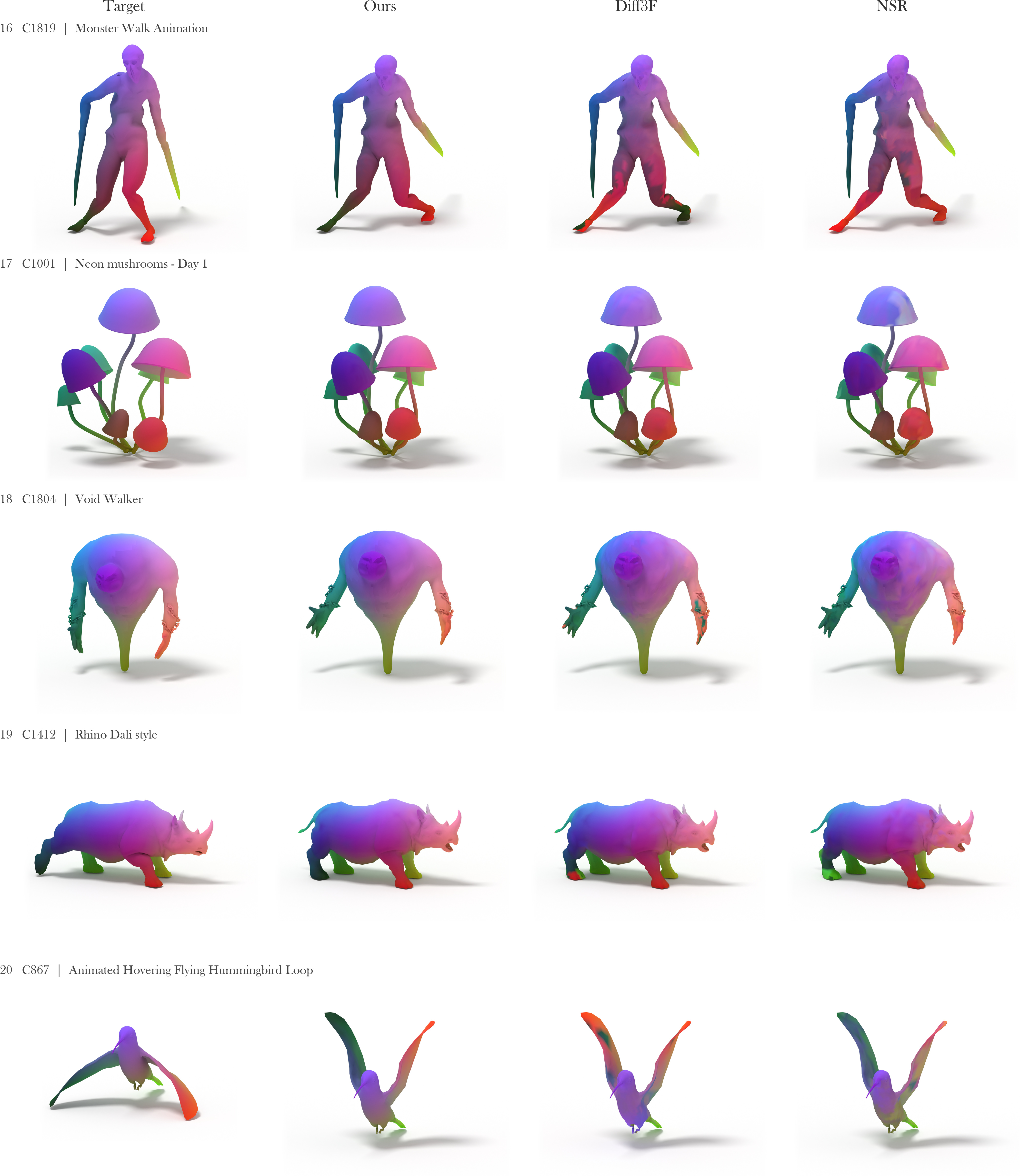}
    \caption{Additional Objaverse-Animatch comparisons. Target colors are transferred to the source by \method{} (Ours), Diff3F~\cite{dutt2024diff3f}, and NSR~\cite{du2025hnsr}.}
    \label{fig:supp-objaverse-best50-04}
\end{figure}
\clearpage
\begin{figure}[H]
    \centering
    \includegraphics[width=0.94\linewidth,height=0.85\textheight,keepaspectratio]{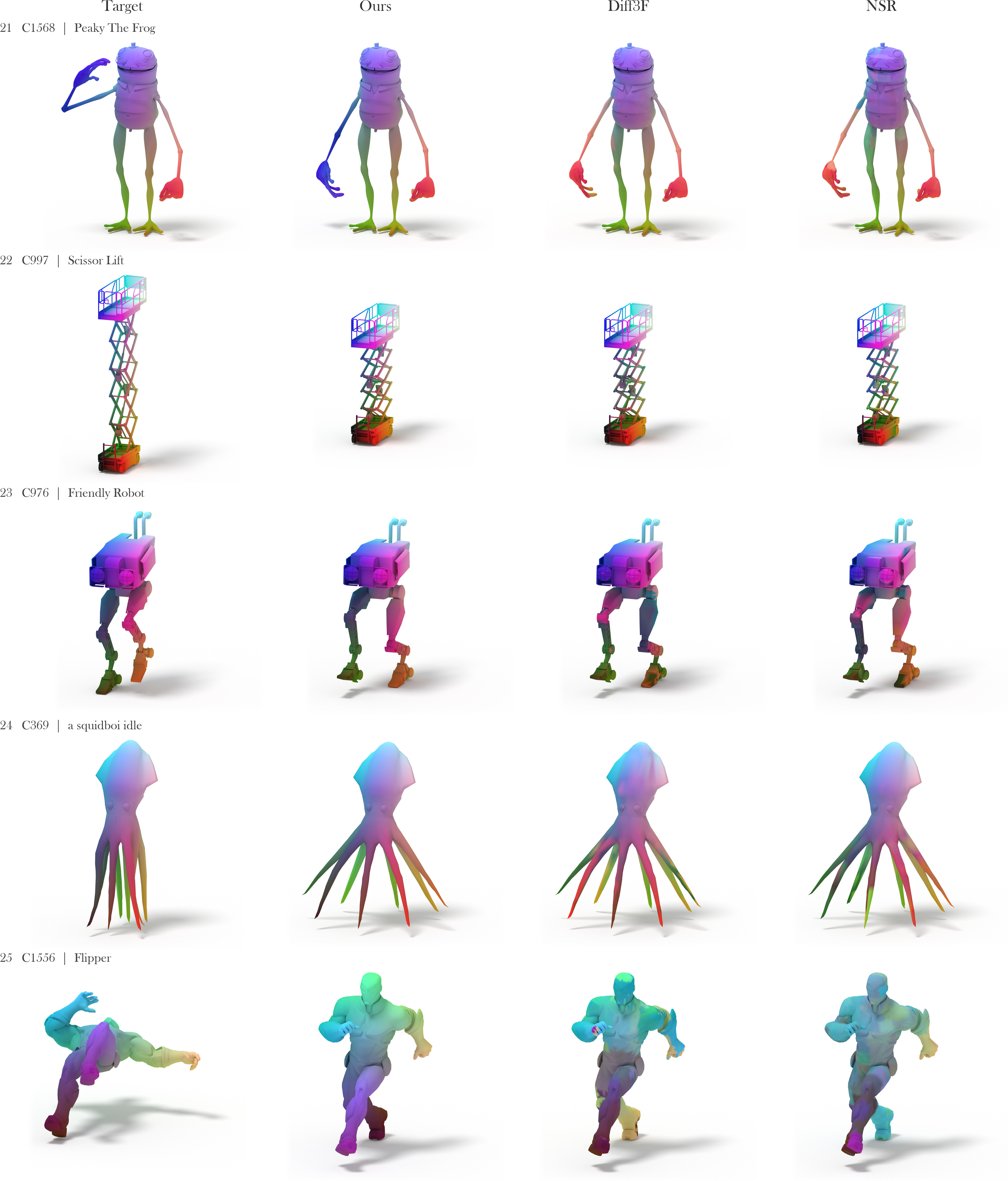}
    \caption{Additional Objaverse-Animatch comparisons. Target colors are transferred to the source by \method{} (Ours), Diff3F~\cite{dutt2024diff3f}, and NSR~\cite{du2025hnsr}.}
    \label{fig:supp-objaverse-best50-05}
\end{figure}
\clearpage
\begin{figure}[H]
    \centering
    \includegraphics[width=0.94\linewidth,height=0.85\textheight,keepaspectratio]{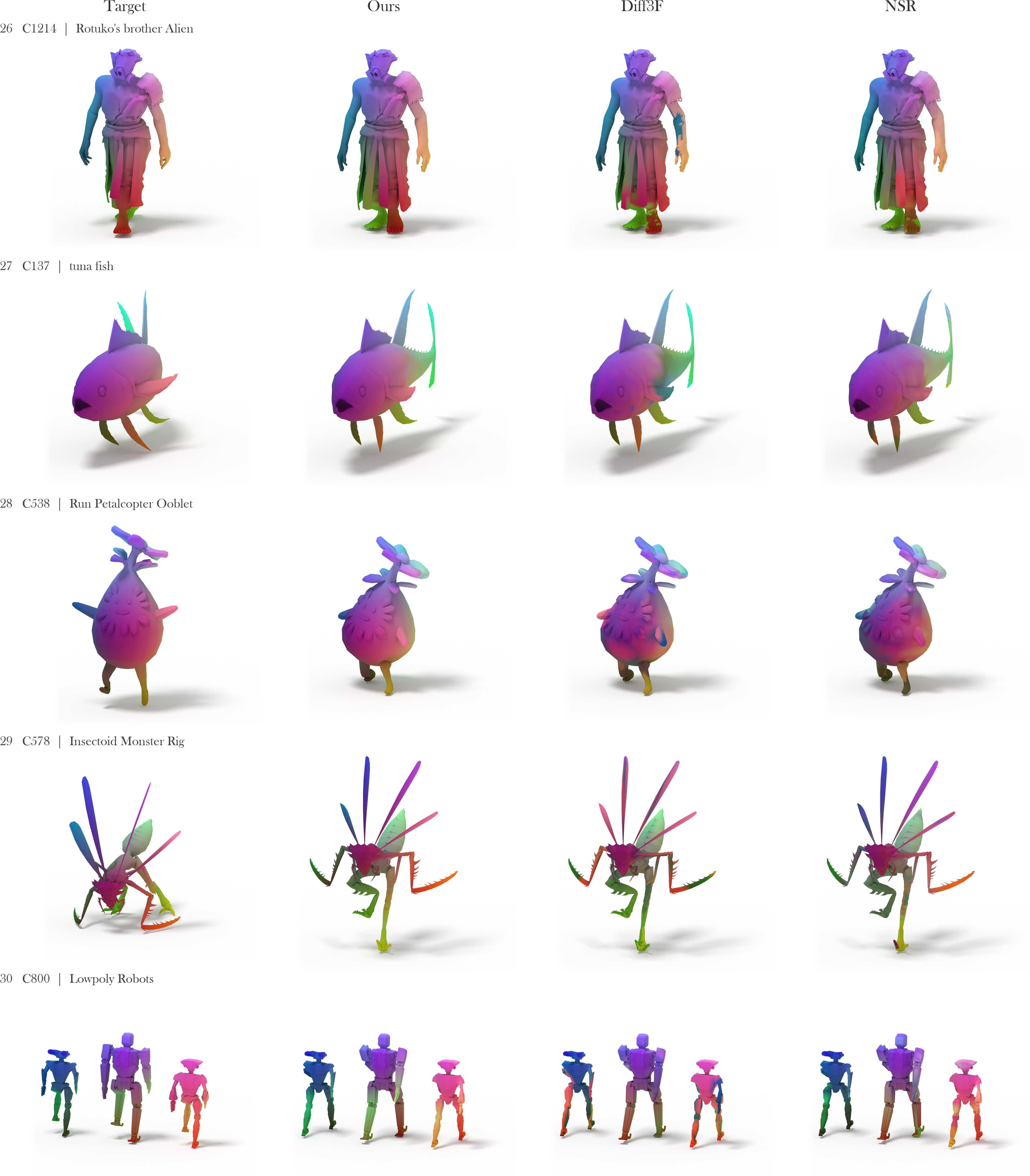}
    \caption{Additional Objaverse-Animatch comparisons. Target colors are transferred to the source by \method{} (Ours), Diff3F~\cite{dutt2024diff3f}, and NSR~\cite{du2025hnsr}.}
    \label{fig:supp-objaverse-best50-06}
\end{figure}
\clearpage
\begin{figure}[H]
    \centering
    \includegraphics[width=0.94\linewidth,height=0.85\textheight,keepaspectratio]{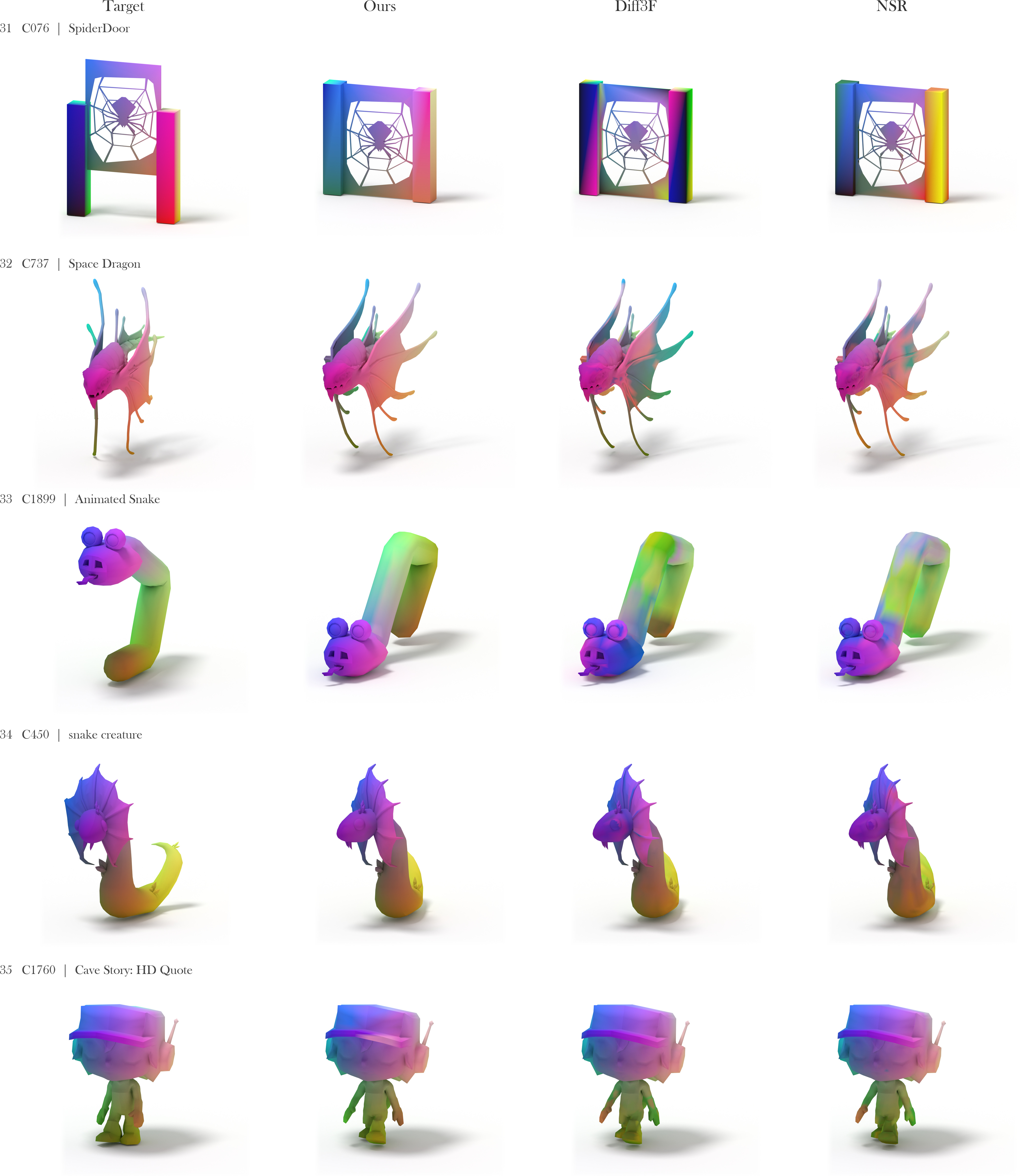}
    \caption{Additional Objaverse-Animatch comparisons. Target colors are transferred to the source by \method{} (Ours), Diff3F~\cite{dutt2024diff3f}, and NSR~\cite{du2025hnsr}.}
    \label{fig:supp-objaverse-best50-07}
\end{figure}
\clearpage
\begin{figure}[H]
    \centering
    \includegraphics[width=0.94\linewidth,height=0.85\textheight,keepaspectratio]{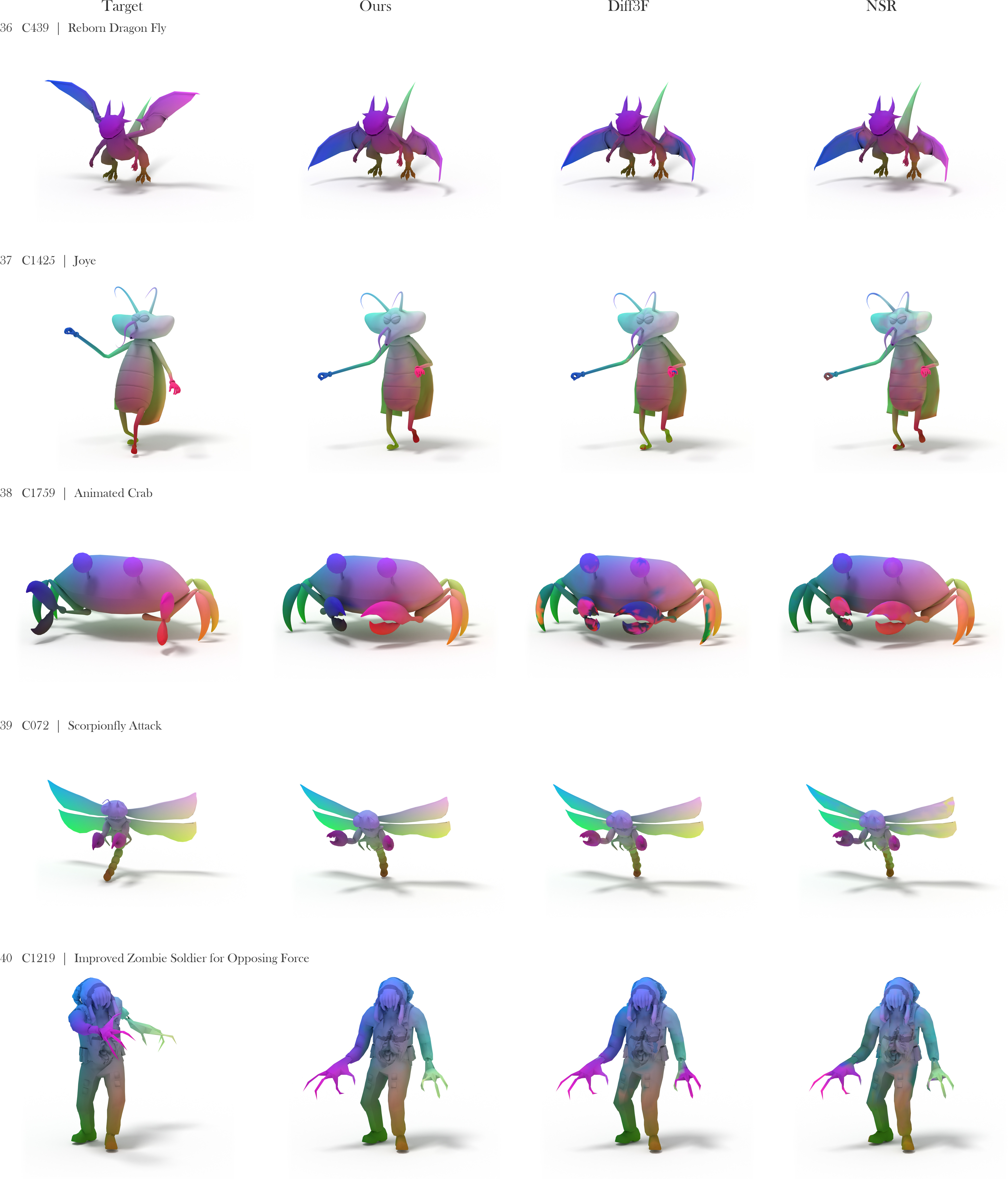}
    \caption{Additional Objaverse-Animatch comparisons. Target colors are transferred to the source by \method{} (Ours), Diff3F~\cite{dutt2024diff3f}, and NSR~\cite{du2025hnsr}.}
    \label{fig:supp-objaverse-best50-08}
\end{figure}
\clearpage
\begin{figure}[H]
    \centering
    \includegraphics[width=0.94\linewidth,height=0.85\textheight,keepaspectratio]{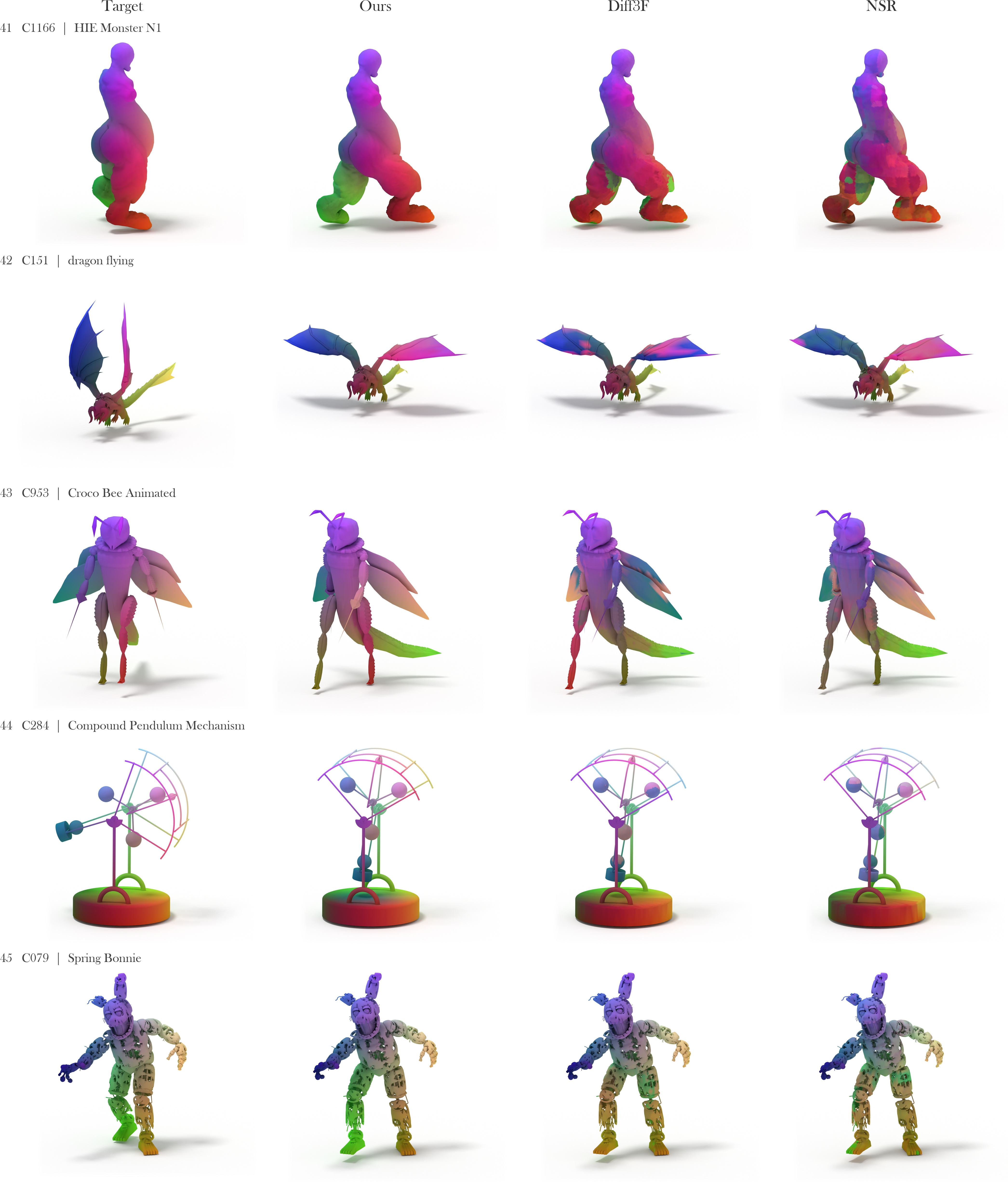}
    \caption{Additional Objaverse-Animatch comparisons. Target colors are transferred to the source by \method{} (Ours), Diff3F~\cite{dutt2024diff3f}, and NSR~\cite{du2025hnsr}.}
    \label{fig:supp-objaverse-best50-09}
\end{figure}
\clearpage
\begin{figure}[H]
    \centering
    \includegraphics[width=0.94\linewidth,height=0.85\textheight,keepaspectratio]{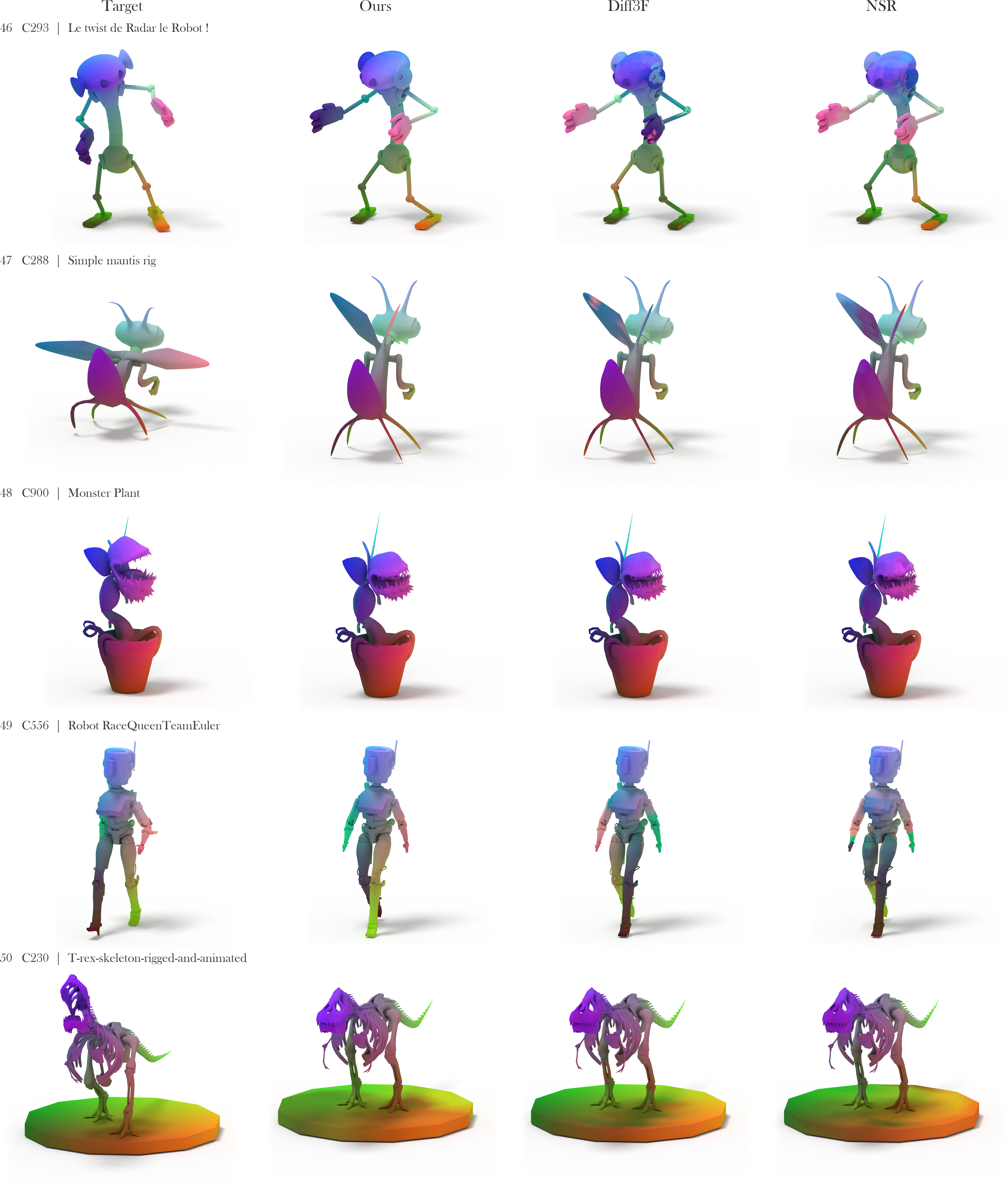}
    \caption{Additional Objaverse-Animatch comparisons. Target colors are transferred to the source by \method{} (Ours), Diff3F~\cite{dutt2024diff3f}, and NSR~\cite{du2025hnsr}.}
    \label{fig:supp-objaverse-best50-10}
\end{figure}


\end{document}